\documentclass[journal]{IEEEtran}
\usepackage{amsmath,amssymb,bm,graphicx,booktabs,array,tabularx,multirow,cite,url,microtype}
\microtypesetup{protrusion=false}
\usepackage[caption=false,font=footnotesize]{subfig}
\usepackage{dblfloatfix}
\usepackage[hidelinks]{hyperref}
\graphicspath{{figures/}}

\newcommand{\Self}{\widehat{\bm s}}
\newcommand{\RT}{\bm y}

\newcommand{\ts}{\footnotesize\renewcommand{\arraystretch}{1.08}\setlength{\tabcolsep}{3pt}}
\newcolumntype{L}[1]{>{\raggedright\arraybackslash}p{#1}}

\makeatletter\def\IEEEbibitemsep{0pt plus .5pt}\makeatother

\title{M-TaSA: Two-Phased Deep Predictive Learning of Multi-Fingertip Tactile Sensory Attenuation for In-Hand Grasp and Manipulation}
\author{Pranav~Ponnivalavan, Satoshi~Funabashi, Alexander~Schmitz, Tetsuya~Ogata, and~Shigeki~Sugano%
\thanks{All authors are with Waseda University, Okubo 3-4-1, Shinjuku, Tokyo 169-8555, Japan.}}
\begin{document}
\bstctlcite{IEEEcontrol}
\maketitle

\begin{abstract}
Humans coordinate multiple fingers during manipulation while distinguishing self-generated touch from object contact. Robots often avoid self-contact, limiting dexterity. Inspired by sensory attenuation, we propose M-TaSA, which separates self-touch learning from task learning to support multi-finger grasping and manipulation: the robot first learns to predict self-touch, the tactile signals produced when its own fingers contact each other, and this prediction is then supplied to the manipulation policy. Phase I learns this self-touch prediction across all fingertips from proprioception and recent tactile history, studying contrastive contact representations, model architecture, input selection, and temporal alignment. Phase II freezes this learned body reference and supplies its predictions alongside raw tactile observations to a recurrent motion learner. We evaluate the approach on a four-fingered, 16-DOF Allegro Hand equipped with XELA uSkin fingertip sensors. Demonstrations cover rugby rotation, sheet extraction, bolt-head turning, and small-bolt turning, with evaluation across 13 objects, including eight unseen during training. Over ten trials per object and policy, self-touch conditioning increases overall success from 46\% to 70\% and unseen-object success from 41\% to 64\%. Motion diagnostics reveal task-dependent changes in finger support, release, and coordination rather than uniformly stronger contact or smoother motion. Contrastive training comparisons provide additional evidence about the learned self-touch reference. These results extend tactile sensory attenuation beyond two-finger precision manipulation and demonstrate its usefulness for dexterous multi-finger grasping and manipulation across objects and tasks.
\end{abstract}

\bstctlcite{IEEEcontrol}
\section{Introduction}
\IEEEPARstart{H}{umans} coordinate several fingers to pinch an object, rotate it, or use a tool. During these actions, tactile feedback comes not only from the object but also from contact between the fingers themselves. Johansson and Flanagan \cite{johansson2009coding} showed that fingertip tactile information is tightly integrated with object manipulation, while Verrel et al. \cite{verrel2013selftouch} showed that self-touch is automatically incorporated into online movement control. Self-touch is therefore not simply an unwanted collision; it is part of the sensorimotor information available during coordinated hand motion.

Humans distinguish these different sources of touch through predictive sensorimotor mechanisms. One important principle is \emph{sensory attenuation}, in which the nervous system predicts the sensory consequences of voluntary movement and makes expected self-generated touch feel weaker. Bays et al. \cite{bays2006attenuation} showed that this attenuation is predictive rather than a subsequent response.

Most manipulation approaches simplify this problem by constraining self-contact or allowing a policy to interpret the complete tactile stream implicitly. This reduces the number of contact states that must be considered, but it also limits the hand when fingers must move close to or against one another. Robotic studies have also shown that self-touch can provide useful information about the robot's own body and contact geometry \cite{gama2023goal}. For dexterous manipulation, self-touch should therefore be modeled and interpreted rather than simply removed.

\begin{figure}[!t]
\centering
\includegraphics[width=.75\columnwidth]{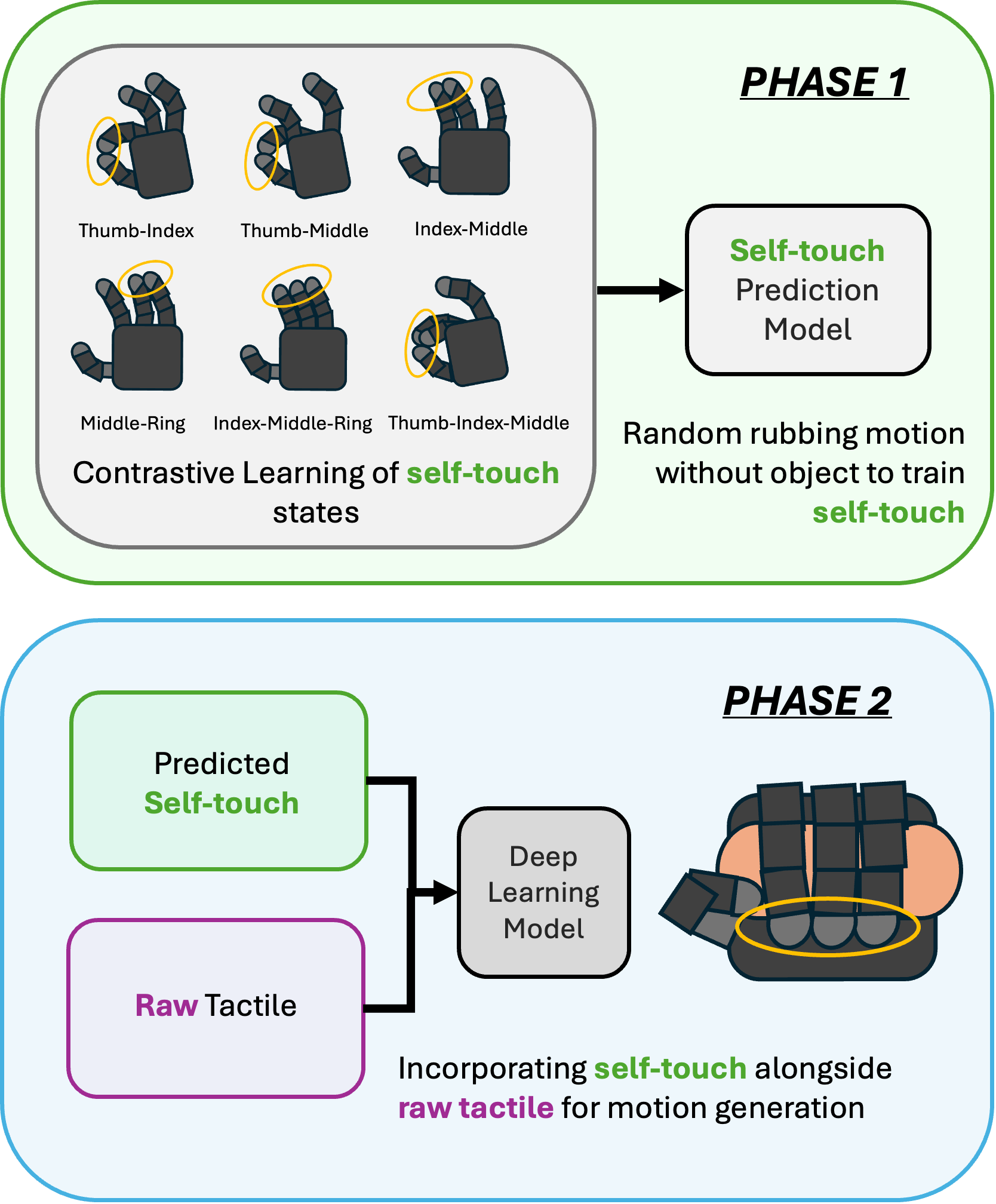}
\caption{Overview of M-TaSA. Phase I learns to predict self-touch from the six finger-contact combinations shown; Phase II supplies the prediction alongside raw touch during motion learning.}
\label{fig:overview}
\end{figure}
This becomes important for \emph{in-hand manipulation}, where the role of each finger changes continuously. A finger may stabilize an object, contact another finger, release, and then establish a new object contact. The same tactile magnitude can therefore have a different meaning depending on the hand configuration and the source of contact. Tactile sensing has already been shown to support learned in-hand manipulation \cite{funabashi2019variable}, while deep predictive learning can model temporal relationships between robot motion and sensory consequences during contact-rich interaction \cite{ichiwara2022contact}. However, these approaches generally do not provide an explicit prediction of tactile feedback generated by the hand's own finger contacts. This leaves the manipulation model to infer self-generated and externally generated contact from the same observation stream.

Our previous TaSA framework \cite{ponnivalavan2026tasa} addressed this problem in a two-finger setting by first learning self-touch as a tactile consequence of the robot's own motion and then using the learned prediction during motion learning. The original predictor, however, inferred self-touch from joint positions and commands alone, which becomes insufficient with four fingers: several fingers can touch at once, different finger combinations can produce similar postures and tactile magnitudes, and as the hand turns an object one finger may release while the others continue to hold it. We therefore first extend TaSA in its two-finger setting to multiple motions and multiple two-finger combinations, with a predictor that adds recent tactile samples and a contact-label objective so that the prediction can track which fingers are touching and how the contact changes over time. M-TaSA then extends this to multi-finger combinations and contacts with different motions, applying the predictor to all four fingertips.

Our contributions in extending TaSA to multi-finger manipulation are threefold:
\begin{itemize}
    \item We extend the self-touch predictor first to multiple motions and multiple two-finger combinations, and then to the whole hand: a predictor with tactile history and a contact-label objective, trained on six two- and three-finger contact patterns across the four fingertips.
    \item We combine tactile prediction with supervised contrastive learning so that the learned representation distinguishes which fingers touch, which accurate regression alone does not guarantee.
    \item We supply the predicted self-touch alongside the measured touch to a recurrent motion learner, giving the policy an explicit reference for separating self-generated from object-generated contact. With this reference, success on rotation, extraction, and turning rises from 46\% to 70\% across 13 objects.
\end{itemize}

\section{Related Work}

\subsection{Sensory Attenuation and Self-Touch}
Sensory attenuation is the phenomenon in which a sensation generated by one's own action feels weaker than the same sensation generated externally, because the sensory consequence of the action is predicted in advance. Blakemore et al. \cite{blakemore1998central} provided early neural evidence that self-generated tactile sensations are attenuated relative to externally generated touch. Kilteni and Ehrsson \cite{kilteni2022predictive} later distinguished predictive attenuation from the broader effect of movement-related tactile gating. They \cite{kilteni2020efference,kilteni2023temporal} further showed that efference-copy information is necessary for attenuation of self-generated touch and that even short temporal mismatches between action and tactile feedback reduce this effect. Together, these studies support the idea that the nervous system predicts the tactile consequences of voluntary movement before contact is fully interpreted.

Self-touch provides a direct case of this prediction because both the movement and the resulting tactile event originate from the body. Kilteni and Ehrsson \cite{kilteni2017body, kilteni2017tool} showed that attenuation of self-generated touch depends on the representation of one's own body, and that the same predictive mechanism can extend through a hand-held tool. In robotics, Roncone et al. \cite{roncone2014automatic} used self-touch for automatic kinematic-chain calibration of the iCub humanoid, while Zenha et al. \cite{zenha2018incremental} used touch events to incrementally adapt a robot body schema. Lanillos and Cheng \cite{lanillos2018adaptive} further used predictive coding for adaptive robot body estimation. These studies use self-touch to estimate the shape and motion of the robot. Here we use it to interpret fingertip signals while the robot handles an object.

\subsection{Tactile Sensing for Manipulation}
Tactile sensing is important for dexterous manipulation because contact state, force distribution, slip, and local geometry are often difficult to infer from vision alone. Dahiya et al. \cite{dahiya2010tactile} reviewed tactile sensing from human and humanoid perspectives, while Kappassov et al. \cite{kappassov2015tactile} surveyed tactile sensing specifically for dexterous robot hands. Tomo et al. \cite{tomo2018uskin} introduced distributed tri-axial uSkin sensing for robot fingertips, Yuan et al. \cite{yuan2017gelsight} developed GelSight for high-resolution geometry and force estimation, and Lambeta et al. \cite{lambeta2020digit} introduced the compact DIGIT tactile sensor. These sensors provide detailed contact information, but the measurement itself does not identify whether the contact was produced by an object or by another part of the robot hand.

Learning-based manipulation with these sensors has developed in three steps, each bringing the field closer to the problem we address. The first step established that touch improves grasping: Calandra et al. \cite{calandra2018more} combined vision and touch for learned grasping and regrasping, and Chen et al. \cite{chen2023vtt} strengthened this cross-modal direction with visuo-tactile transformers. The second step moved to multi-finger hands, where the signals of several fingertips must be interpreted together: Funabashi et al. \cite{funabashi2020multifingered} processed tactile information distributed across a multi-finger hand with graph convolutional networks, Andrychowicz et al. \cite{andrychowicz2020learning} demonstrated learned dexterous in-hand manipulation with an anthropomorphic hand, and Sievers et al. \cite{sievers2022learning} showed that continuous in-hand regrasping can be learned from tactile and proprioceptive information without vision. The third step asked what the tactile representation itself should capture: Guzey et al. \cite{guzey2023dexterity,guzey2024seetotouch} learned tactile representations through self-supervised play and visual incentives, Yu et al. \cite{mimictouch2023} transferred tactile-guided strategies from human demonstrations, Zhao et al. \cite{zhao2025t3} learned representations that transfer across sensors and tasks, and Doshi et al. \cite{doshi2022contactconfiguration} highlighted the importance of regulating contact configurations during manipulation of unknown objects.

Along this progression, however, one source of ambiguity has remained: touch is treated as a single observation stream, and none of these methods explicitly distinguishes contact generated by the hand itself from contact generated by the object. For multi-finger manipulation, where fingers routinely touch one another while holding an object, modeling expected self-touch is the missing step that lets the policy interpret tactile feedback by its source.

\subsection{Contrastive Learning for Predictive Representations}
Predictive coding describes perception as a process of comparing expected and observed sensory signals \cite{rao1999predictive}. Inspired by this view, deep predictive learning models the sensory consequences of motor actions. Kawaharazuka et al. \cite{kawaharazuka2024deep} learned predictive models of body--environment interactions, while Suzuki et al. \cite{suzuki2023hierarchical} modeled sensory attenuation under action--outcome delays. In human self-touch, attenuation depends on expected finger contact, motivating robotic representations that capture which fingers interact and the tactile consequences of their motion.

Contrastive learning offers a way to organize these representations by bringing related observations closer and separating unrelated ones. Van den Oord et al. \cite{oord2018representation} combined this principle with future latent prediction through contrastive predictive coding. For touch, Zambelli et al. \cite{zambelli2021touch} learned representations through cross-modal self-supervision, while Kerr et al. \cite{kerr2023selfsupervised} and Rodriguez et al. \cite{rodriguez2024contrastive} used contrastive learning to align visual--tactile observations and signals from different tactile sensors, respectively.

These works learn tactile representations across modalities or across sensors. Our purpose is different: the self-touch representation must distinguish which of the robot's own fingers are in contact, because with four fingers different contact combinations can produce similar tactile magnitudes, and accurate regression alone does not guarantee that the learned features separate them. We therefore adopt supervised contrastive learning \cite{khosla2020supervised} to organize the predictor's features by contact combination; how this objective is combined with the prediction loss is described in Section~\ref{sec:method}.

\section{Method}
\label{sec:method}
M-TaSA keeps the two-phase structure of TaSA. Phase I learns self-touch without objects. Phase II freezes that model and uses its output during motion learning.

\begin{figure}[!t]
\centering
\includegraphics[width=0.85\columnwidth]{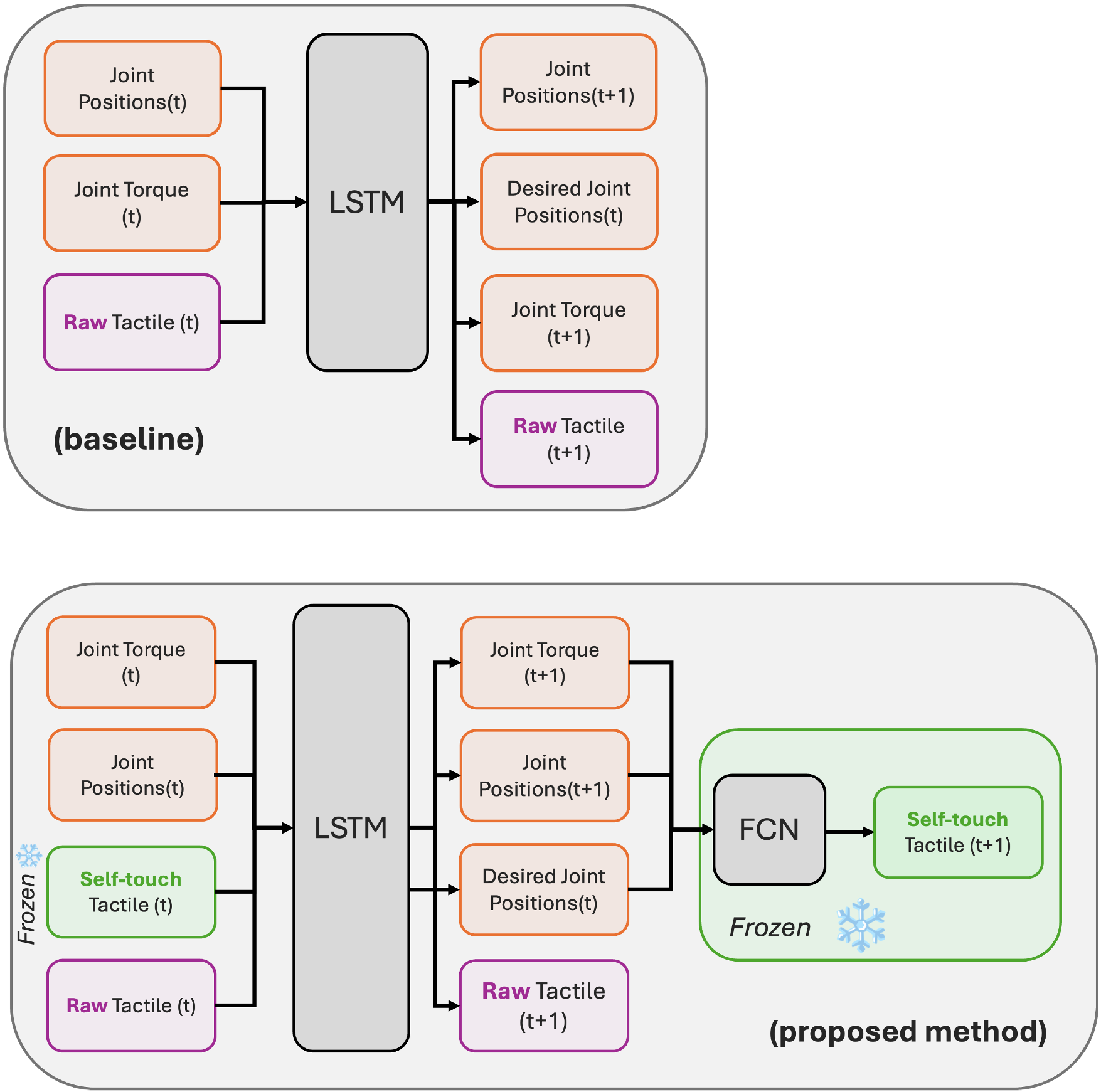}
\caption{Baseline and self-touch-conditioned motion learning. The self-touch predictor remains frozen. Table~\ref{tab:rnn} gives the policy inputs and outputs for the four-finger hand.}
\label{fig:policy}
\end{figure}

TaSA used two fingers of an Allegro Hand (thumb and index), with eight active joints and 30 tri-axial XELA uSkin taxels per fingertip, giving 180 tactile channels. In Phase I, an FCN predicted self-touch from joint positions and commands, using random thumb--index motions with open pinches, closed pinches, and rubbing. In Phase II, an LSTM received joint positions, raw touch, and predicted self-touch, all concatenated. The predicted posture and command were fed back to the frozen FCN to estimate the next self-touch (Fig.~\ref{fig:policy}). For two-finger motion, the predictor used in this work differs from the original mainly in its inputs: recent tactile samples and a contact-label objective are added, as detailed below.

M-TaSA changes this in four ways: (i) it extends the hand to four fingers and multi-finger contacts; (ii) it adds new predictor inputs; (iii) it adds a contrastive objective to separate contacts; and (iv) it ablates the predictor design. Table~\ref{tab:tasa_vs_mtasa} lists all differences.

\begin{figure}[!t]
\centering
\includegraphics[width=0.92\columnwidth]{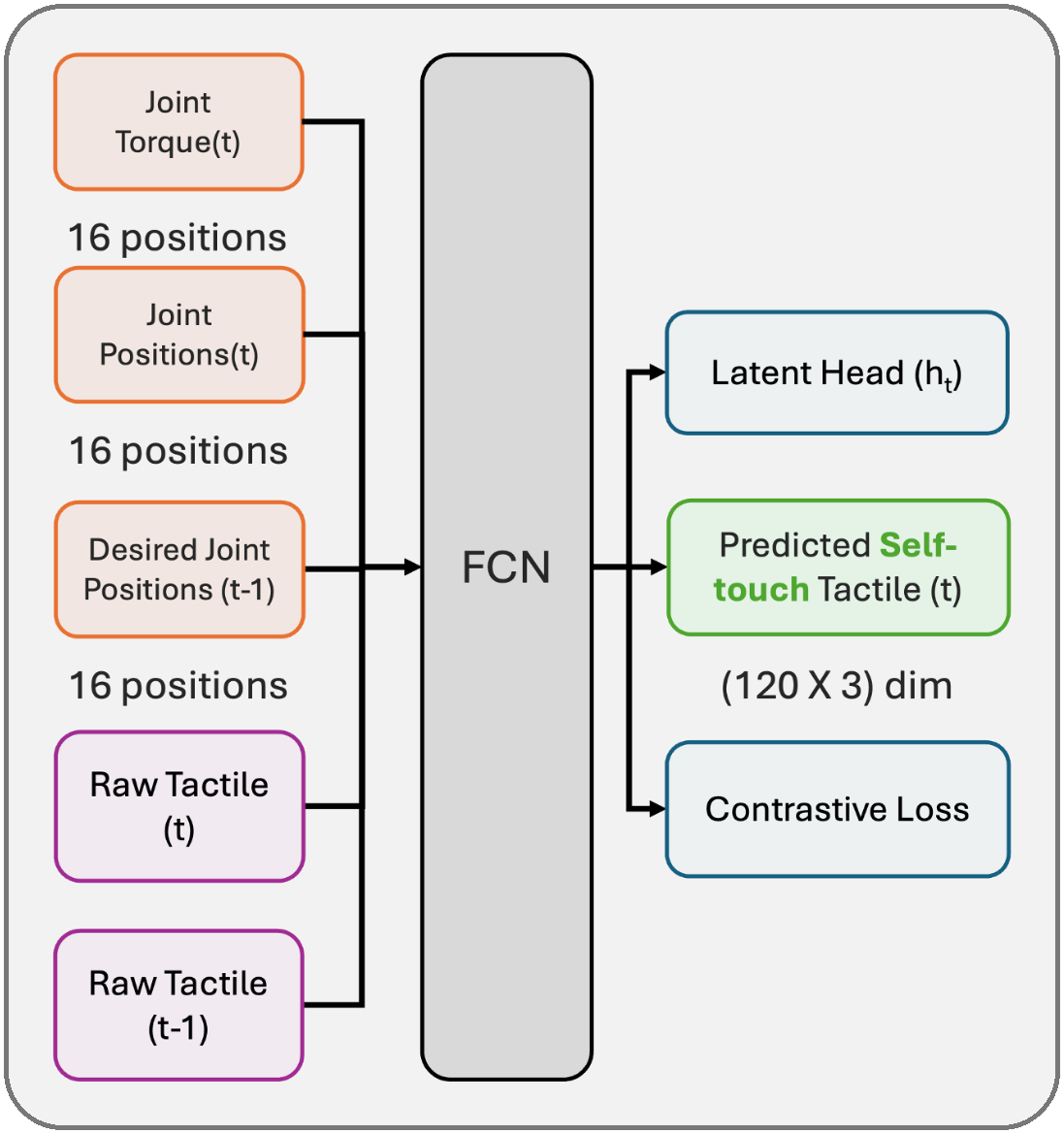}
\caption{Self-touch predictor design, illustrating the candidate proprioceptive and tactile inputs, the backbone, and the contrastive head. The six self-touch configurations themselves are shown in Fig.~\ref{fig:overview}. Table~\ref{tab:selftouch_network} lists the inputs used by the selected model.}
\label{fig:variants}
\end{figure}

\subsection{Phase I: Object-Free Multi-Finger Self-Touch}
M-TaSA uses all four fingers: 16 active joints and 120 tri-axial taxels, giving 360 tactile channels. The hand still touches itself without any object. The fingers approach, make contact, rub, and release, and the measured tactile signals are the regression targets. TaSA described contact by type for a single finger pair. M-TaSA describes contact by which fingers touch. We study six combinations, including two three-finger contacts (illustrated in Fig.~\ref{fig:overview}):
\begin{equation}
\mathcal C=\{\mathrm{TI},\mathrm{TM},\mathrm{IM},\mathrm{MR},\mathrm{IMR},\mathrm{TIM}\},
\label{eq:contacts}
\end{equation}
where T, I, M, and R are the thumb, index, middle, and ring fingers. A contact label only says which fingers touch. It is not a discrete command that the policy must follow.

The original TaSA predictor used joint positions and commands. For two-finger motion, the predictor now takes a window of sensor inputs (Fig.~\ref{fig:variants}). In M-TaSA it predicts touch for four fingertips:
\begin{equation}
\Self_t=f_\phi(\bm x_t^{\mathcal I}),\quad
\bm x_t^{\mathcal I}\subseteq[\bm q_t,\dot{\bm q}_t,\bm\tau_t,\bm u_{t-1},\mathcal H_t].
\label{eq:prior}
\end{equation}
The new inputs are joint velocity $\dot{\bm q}_t$, joint torque $\bm\tau_t$, and tactile history $\mathcal H_t$. Torque is useful with four fingers because fingers pressing on each other can hold the same posture with different contact forces. 

\subsection{Contrastive Contact Representation}
With two fingers there is only one contact pair, but with four fingers, different contacts can give similar tactile amplitudes. Accurate regression therefore does not guarantee features that separate contacts. We compare encoders trained with regression alone against encoders that also use supervised contrastive learning \cite{khosla2020supervised}. Let $\bm z_i$ be a normalized embedding, $P(i)$ the positives with the same contact label, and $\tau_c$ a temperature. The contrastive loss is
\begin{equation}
\mathcal L_{\rm con}=-\frac1N\sum_i\frac1{|P(i)|}\sum_{p\in P(i)}
\log\frac{\exp(\bm z_i^\top\bm z_p/\tau_c)}
{\sum_{a\ne i}\exp(\bm z_i^\top\bm z_a/\tau_c)}.
\end{equation}
We train with $\mathcal L_{\rm reg}+\lambda_c\mathcal L_{\rm con}$. The first term fits the tactile targets, as in TaSA. The second groups features by contact, without imposing discrete control modes. Contact labels are used only in Phase I training, not in Phase II.

\subsection{Phase II: Motion Learning With a Frozen Reference}
Phase II follows TaSA. After Phase I, we freeze $\phi$. The baseline and self-touch observations are
\begin{equation}
\bm o_t^{\rm RT}=[\bm q_t,\RT_t],\qquad
\bm o_t^{\rm Self}=[\bm q_t,\RT_t,\Self_t].
\end{equation}
Throughout this paper, we call the policy trained on the baseline observation \emph{RT} (raw touch) and the policy that additionally receives the predicted self-touch \emph{RT+Self}. With four fingers, these observations have 376 and 736 dimensions, compared with 188 and 368 in TaSA. A recurrent policy predicts the next joint state, the desired command, and the next touch:
\begin{equation}
(\hat{\bm q}_{t+1},\hat{\bm u}_t,\hat{\RT}_{t+1},\bm h_t)
=\pi_\theta(\bm o_t,\bm h_{t-1}).
\label{eq:policy}
\end{equation}
The policy is trained on demonstrated sensorimotor sequences, and the hand controller executes the predicted joint commands. We keep the TaSA LSTM (100 hidden units, $100\!\to\!128\!\to\!196$ decoder) and widen its output to 392 for four fingers. Because the new predictors may use torque and tactile history, $\Self_t$ is computed from the measured inputs in Eq.~\eqref{eq:prior} at each step.

We freeze the predictor so that task training cannot change the object-free reference. Raw touch is kept alongside self-touch, so that information lost by imperfect cancellation, such as preload and object-modified self-contact, stays available. The two signals are concatenated, not subtracted, and the policy learns how to compare them. As in TaSA, our experiments compare raw touch alone with raw touch plus frozen self-touch.

\begin{table}[!t]
\caption{Differences between TaSA and M-TaSA.}
\label{tab:tasa_vs_mtasa}
\centering
\setlength{\tabcolsep}{3pt}
\small
\renewcommand{\arraystretch}{1.15}
\begin{tabular}{@{}>{\raggedright\arraybackslash}p{0.27\columnwidth}>{\raggedright\arraybackslash}p{0.30\columnwidth}>{\raggedright\arraybackslash}p{0.37\columnwidth}@{}}
\hline
Component & TaSA \cite{ponnivalavan2026tasa} & M-TaSA (ours) \\
\hline
Active fingers & Thumb, index & Thumb, index, middle, ring \\
Active joints & 8 & 16 \\
Taxels / channels & 60 / 180 & 120 / 360 \\
Self-touch data & One finger pair; open pinch, closed pinch, rubbing & Six two- and three-finger combinations, Eq.~\eqref{eq:contacts} \\
Predictor inputs & $[\bm q_t,\bm u_{t-1}]$ & Subsets of $[\bm q_t,\dot{\bm q}_t,\bm\tau_t,\bm u_{t-1},\mathcal H_t]$ \\
Predictor backbone & FCN & FCN and newer backbones (ablated) \\
Tactile context & None & Tactile history; optional current touch \\
Training objective & Regression & Regression $+$ supervised contrastive \\
Policy input (RT / RT$+$Self) & 188 / 368 & 376 / 736 \\
Policy output & 196 & 392 \\
\hline
\end{tabular}
\end{table}

\newcommand{\evalheading}[1]{\subsubsection{#1}}

\section{Experiments}
\label{sec:experiments}

The experiments comprise empty-hand self-touch prediction
(Phase I) and object manipulation (Phase II). We report three
published TaSA insertion tasks \cite{ponnivalavan2026tasa}
and five new multi-finger settings, followed by their
evaluation protocols.

\subsection{Platform and Data Collection}

We use a fixed-base Allegro Hand (Wonik Robotics) with
16 degrees of freedom and four curved uSkin fingertip
sensors (XELA Robotics) \cite{tomo2018uskin}. Each fingertip
contains 30 tri-axial taxels measuring shear ($F_x,F_y$)
and normal ($F_z$) signals, giving 360 tactile channels
across the hand. Taxel spacing is approximately 6.5~mm.

\begin{figure}[t]
\centering
\includegraphics[
    width=0.48\columnwidth,
    height=1.4in,
    keepaspectratio
]{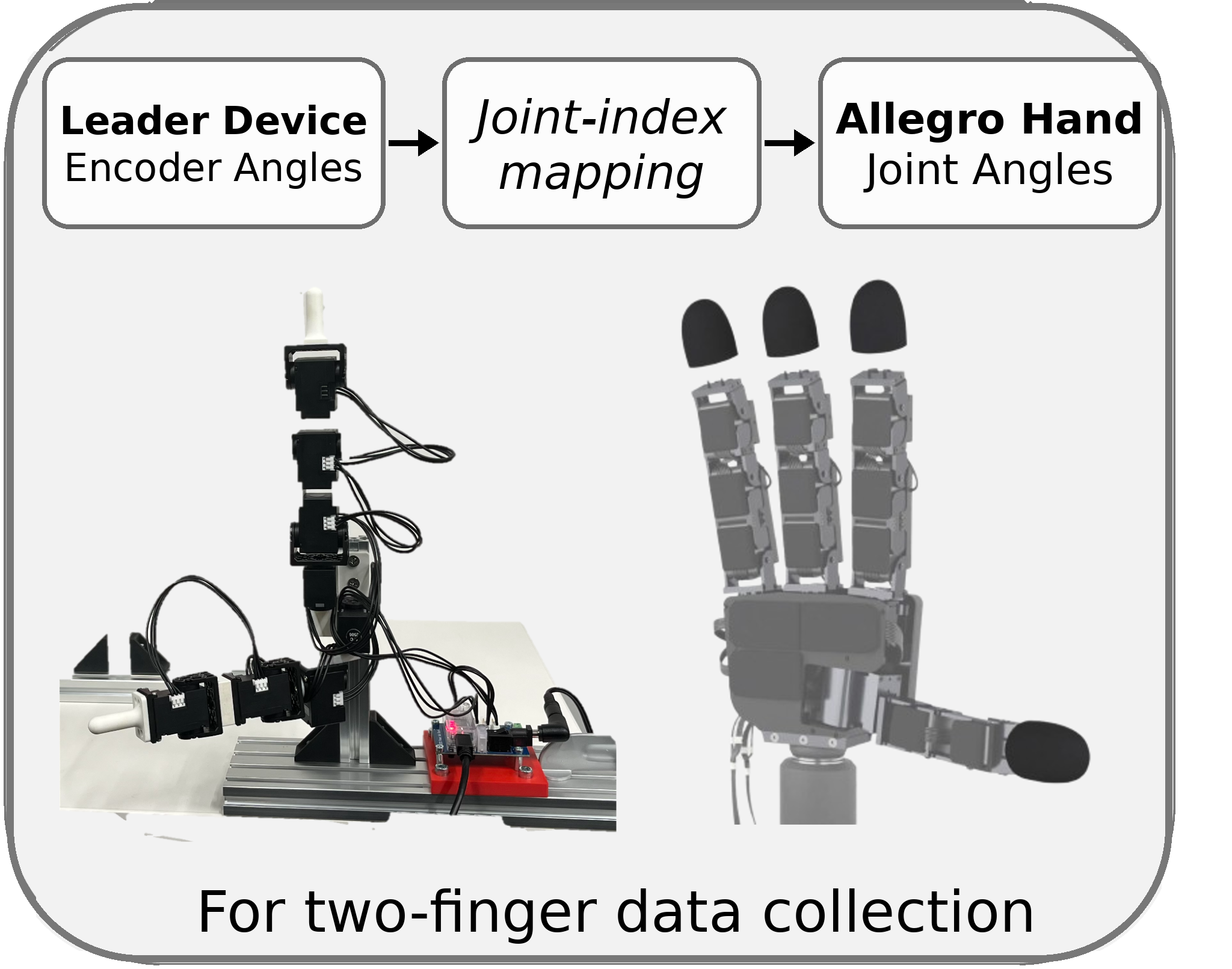}\hfill
\includegraphics[
    width=0.48\columnwidth,
    height=1.4in,
    keepaspectratio
]{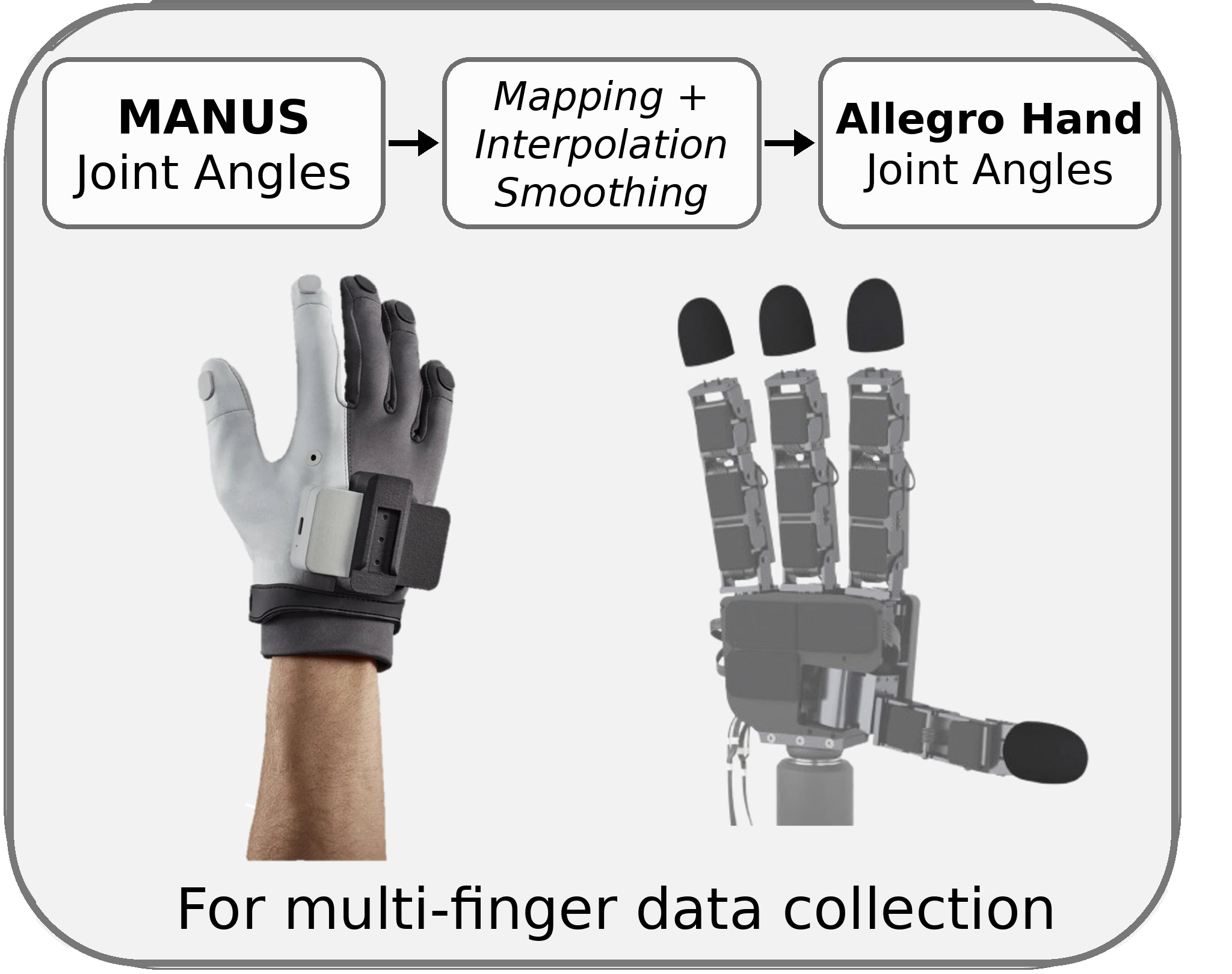}
\caption{TaSA leader--follower interface (left)
\cite{ponnivalavan2026tasa} and Manus glove interface
for M-TaSA (right).}
\label{fig:setup}
\end{figure}

TaSA used thumb--index demonstrations collected through
a Dynamixel leader--follower interface and U2D2 board.
M-TaSA uses all four fingers with Manus glove fingertip
retargeting (Fig.~\ref{fig:setup}). Results are reported
separately because the interfaces and training settings differ.

\subsection{Phase I: Self-Touch Prediction}

The empty-hand dataset contains 1,500 episodes of 400 steps,
with approximately 250 episodes per configuration:
thumb--index, thumb--middle, index--middle,
middle--ring,
index--middle--ring, and thumb--index--middle.

\subsubsection{Network Architecture}

The selected predictor, referred to as the contrastive FCN,
includes a temporal convolutional core
(Table~\ref{tab:selftouch_network}). Joint positions and
torques are encoded finger by finger into 128 features.
These are combined with two preceding tactile frames
($H=2$), producing an 848-dimensional input. The target is the current timestep.

All five backbones compared in the ablations (Table~\ref{tab:phase1_grid}) predict the same 360 tactile channels. The FCN uses dilated causal convolutions to combine nearby samples over progressively longer windows. The temporal mixer uses feedforward layers to combine information across timesteps and features. The GRU updates a gated memory at each step, and attention weights the relevant hidden states. The transformer uses self-attention to relate samples across the input window. Mamba updates a state-space model whose response depends on the current input. Each backbone is trained with and without the contrastive term.

\begin{table}[t]
\caption{Phase I Ablations}
\label{tab:phase1_grid}
\centering
\footnotesize
\renewcommand{\arraystretch}{1.08}
\begin{tabular}{@{}L{0.25\columnwidth}
L{\dimexpr0.75\columnwidth-2\tabcolsep\relax}@{}}
\hline
Factor & Settings \\
\hline
Backbone &
FCN, GRU--attention, temporal mixer, transformer,
Mamba; with/without contrastive learning \\
History $H$ &
0 or 2 preceding frames for backbone comparisons \\
\hline
\end{tabular}
\end{table}

Six configuration-specific heads predict tactile signals.
For each fingertip, outputs are averaged over enabled heads
containing that finger. A fixed per-task configuration vector
selects these heads during Phase II, while predictor weights
remain frozen.

\begin{table}[t]
\caption{Self-Touch Network Architecture}
\label{tab:selftouch_network}
\centering
\footnotesize
\setlength{\tabcolsep}{4pt}
\renewcommand{\arraystretch}{1.08}
\begin{tabular}{@{}L{0.24\columnwidth}
L{\dimexpr0.76\columnwidth-2\tabcolsep\relax}@{}}
\hline
Component & Setting \\
\hline
Input &
$(16\ \text{positions}+16\ \text{torques})\to128$;
$128+2\times360=848$ features \\
Projection &
Linear $848\to128$; LayerNorm, GELU \\
Temporal core &
6 causal residual blocks; width 128, kernel 5;
dilations $\{1,2,4,8,16,32\}$;
GELU, LayerNorm \\
Decoders &
6 heads: $128\to256\to90$ per included finger;
GELU; 360 aggregated outputs \\
Contrastive head &
Attention pooling; $128\to128\to64$;
GELU, $L_2$ normalization \\
Classifier &
Linear $128\to6$ \\
Dropout & 0.1 in input projection, core, and decoders \\
\hline
\end{tabular}
\end{table}

\subsubsection{Training}

The objective combines fingertip-weighted Huber-based
tactile loss, supervised contrastive loss (weight 0.35),
and cross-entropy (weight 0.25). Tactile weights are
3.4, 3.4, 2.4, and 2.8 for index, thumb, middle, and ring,
respectively. Contrastive temperature is 0.05, with
negative pairs down-weighted according to contact-set overlap.

Training uses AdamW for 500 epochs, an initial learning rate
of $2\times10^{-4}$, and weight decay of $10^{-2}$.
The learning rate becomes 0.35 and 0.12 of its initial value
at epochs 250 and 400. Batch sizes are 64 episodes for
backbone/contrastive comparisons and 4 for input
comparisons. All runs use gradient clipping at 2.0 and
mixed precision on an NVIDIA GeForce RTX 4070 Ti SUPER.
Within each comparison, every network pattern shares this
same setting, with no per-model tuning, so that the
differences reported in Section~\ref{sec:phase1} reflect
architecture and inputs; all backbones converged stably
under it.

\subsection{Phase II: Extension of TaSA to M-TaSA}

The original TaSA study focused on precision insertion using two fingers (thumb and index) and a single manipulation movement. The insertion results are reported in Table~\ref{tab:tasa}. In this study, M-TaSA extends the framework to four-finger manipulation with a wider range of objects and movements.

\begin{figure}[t]
    \centering
    \includegraphics[width=0.78\columnwidth]{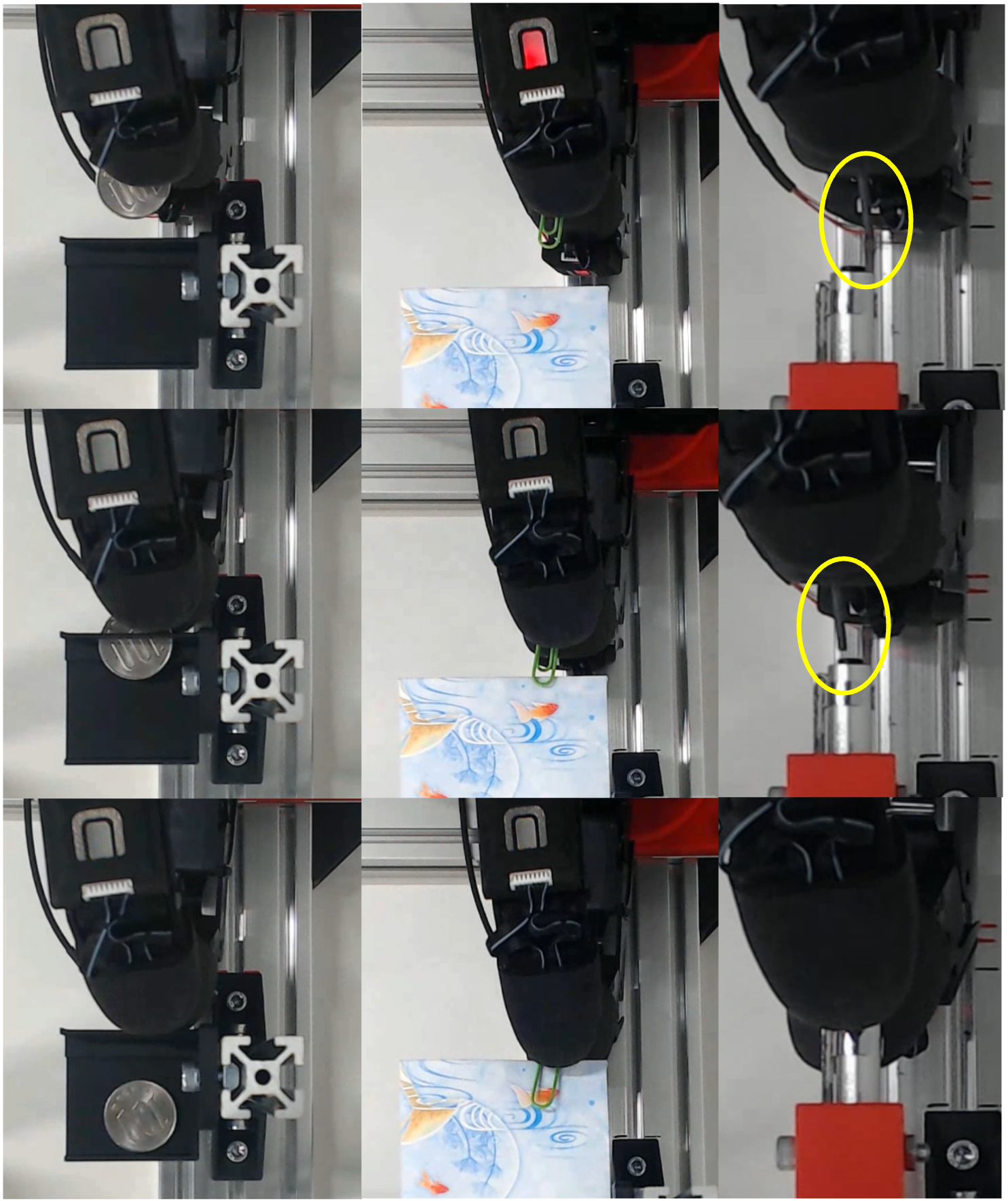}
    \caption{Paper clip, coin, and pencil lead insertion tasks from the original TaSA study, reproduced from \cite{ponnivalavan2026tasa}.}
    \label{fig:tasa}
\end{figure}

The original TaSA experiments included three precision insertion tasks: \textit{Paper Clip Fixing}, \textit{Coin Insertion}, and \textit{Pencil Lead Insertion}, as shown in Fig.~\ref{fig:tasa}. Paper Clip Fixing used 28- and 50-mm clips at three positions (front, middle, and back), with the middle position reserved for testing. Coin Insertion used 1-, 100-, and 500-yen coins (20--26.5~mm in diameter) inserted into a $32 \times 2$-mm slot, with the left and right positions used for training and the middle position for testing. Pencil Lead Insertion used five HB lead diameters (0.7--2.0~mm) at angles of $\{-20,-10,0,10,20\}^{\circ}$. Training used 0.7-, 1.3-, and 2.0-mm leads at $\{-20,0,20\}^{\circ}$, while the remaining combinations were reserved for testing.

M-TaSA extends these insertion tasks to additional manipulation movements, including twisting and finger-gaited turning. For twisting, three bolt sizes (M2, M2.6, and M3) and four bolt-head shapes (hexagonal, circular, triangular, and square) are evaluated.

Two further manipulation tasks are considered: object rotation and pull-grasp manipulation. Object rotation is evaluated using a soft rugby ball, a playing cube, and a rabbit toy. Pull-grasp manipulation is evaluated using three tissue materials of different thicknesses: 0.07-mm Kimwipe, 0.12-mm regular tissue, and 0.4-mm Kimtowel. These additional objects and their corresponding manipulation tasks are summarized in Table~\ref{tab:new_tasks}. Throughout this paper, \emph{unseen} denotes objects or conditions absent from the demonstrations; the policies are evaluated on them without any retraining or fine-tuning.

\begin{table}[t]
\caption{Multi-Finger Training and Unseen Objects}
\label{tab:new_tasks}
\centering
\footnotesize
\renewcommand{\arraystretch}{1.08}
\begin{tabular}{@{}L{0.24\columnwidth}L{0.24\columnwidth}
L{\dimexpr0.52\columnwidth-4\tabcolsep\relax}@{}}
\hline
Task & Training & Unseen \\
\hline
Rotation & Rugby & Cube, rabbit \\
Extraction & Kimwipe & Tissue, Kimtowel \\
Head turning & Hex head & Circle, triangle, square \\
Bolt turning & M3, M2 & M2.6 \\
\hline
\end{tabular}
\end{table}

RT+Self and RT share the recurrent architecture in
Table~\ref{tab:rnn}, differing only in the self-touch input.
Both use AdamW for 5,000 epochs with a learning rate of
$2\times10^{-4}$, weight decay of $10^{-4}$, batch size
of 16 demonstrations, and gradient clipping at 1.0.
Gaussian noise ($\sigma=0.02$) is added to scaled tactile
and joint inputs. Training uses the Phase I GPU.
The checkpoint with the lowest demonstration-set loss,
checked every 50 epochs, is deployed; no demonstrations
are excluded from training for checkpoint selection.

\begin{table}[t]
\caption{Multi-Finger Motion-Learning Architecture}
\label{tab:rnn}
\centering
\footnotesize
\renewcommand{\arraystretch}{1.08}
\begin{tabular}{@{}L{0.24\columnwidth}L{0.38\columnwidth}
L{\dimexpr0.38\columnwidth-4\tabcolsep\relax}@{}}
\hline
Component & RT+Self & RT only \\
\hline
Inputs &
$\bm q_t,\RT_t,\Self_t$;
736 channels &
$\bm q_t,\RT_t$;
376 channels \\
Core &
\multicolumn{2}{L{\dimexpr0.76\columnwidth-2\tabcolsep\relax}@{}}
{LSTMCell, 100 hidden units} \\
Decoder &
\multicolumn{2}{L{\dimexpr0.76\columnwidth-2\tabcolsep\relax}@{}}
{Linear $100\to128$, ReLU, Linear $128\to392$} \\
Outputs &
\multicolumn{2}{L{\dimexpr0.76\columnwidth-2\tabcolsep\relax}@{}}
{$\hat{\RT}_{t+1}$: 360;
$\hat{\bm q}_{t+1}$: 16;
$\hat{\bm u}_t$: 16} \\
\hline
\end{tabular}
\end{table}

\begin{figure}[!t]
\centering
\includegraphics[width=\columnwidth]{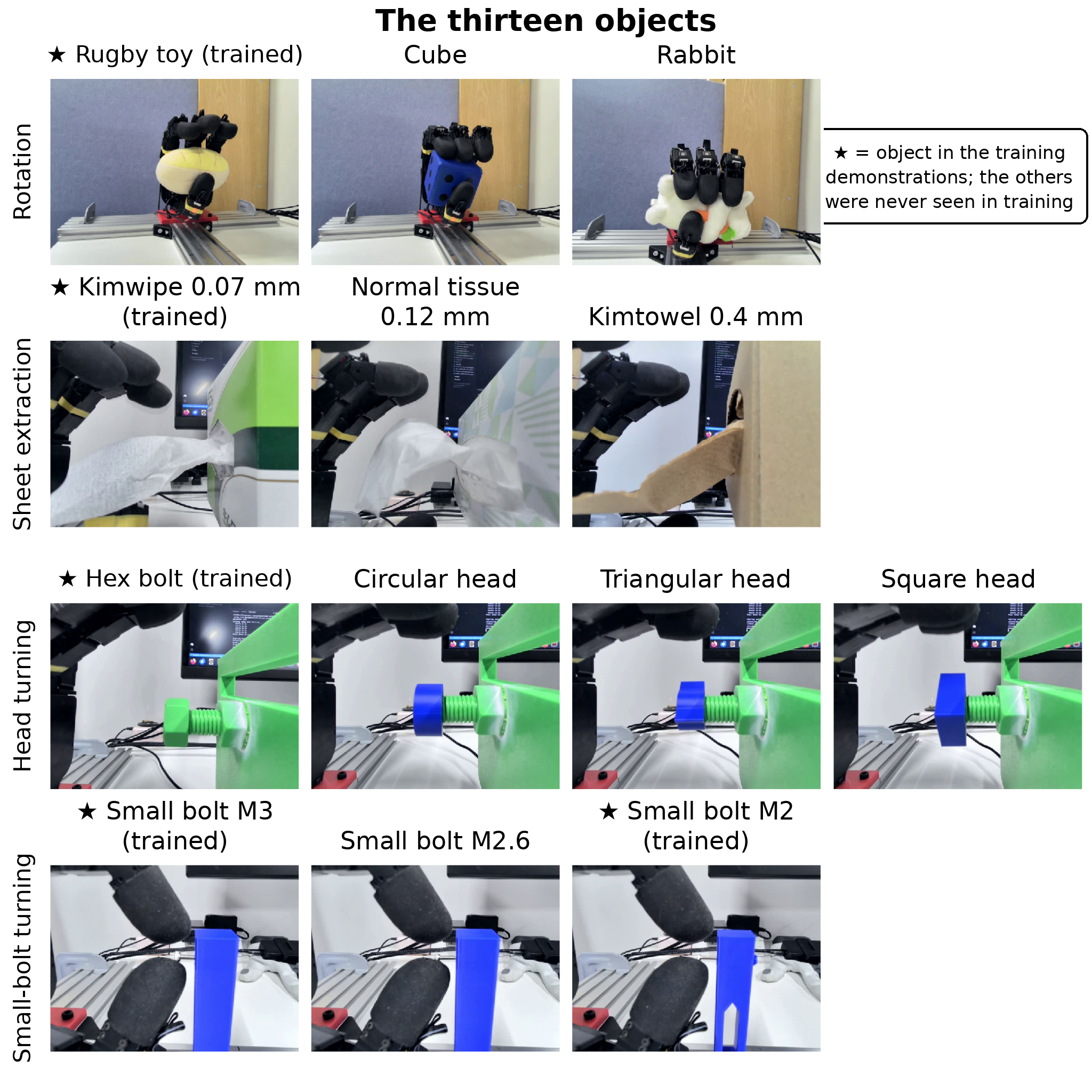}
\caption{Five trained settings (stars) and eight unseen
conditions. Stars identify objects used in the demonstrations.}
\label{fig:objects}
\end{figure}

\subsection{Evaluation Protocols}
\label{sec:eval_protocols}

\evalheading{Self-Touch Prediction}
\label{sec:eval_selftouch}

Within each configuration, the last 20\% of episodes by
index form the test set (approximately 300 episodes overall);
the remainder are used for training. The final checkpoint
at epoch 500 is evaluated.

Tactile channels are scaled from their 2nd--98th percentiles
to $[0.1,0.9]$ and clipped. Joint positions and torques use
min--max scaling to the same range. Predictions are unscaled
before computing mean absolute error over 360 channels.
Raw accuracy is the percentage of taxels predicted within
200 raw units; active-taxel accuracy restricts this measure
to taxels with measured values of at least 200 units.

\evalheading{Success-Rate Comparison}

Each object has ten trials per policy. Rotation requires at least $90^{\circ}$ about the intended axis without dropping the object. Extraction requires at least 5~cm without tearing or dropping the sheet. Large-head and small-bolt turning require one and three complete turns, respectively.

The multi-finger tasks provide 130 trials per policy:
50 on trained objects and 80 on unseen objects.
RT+Self and RT are compared on each group and overall,
using two-sided Fisher exact tests.

\evalheading{Contrastive Predictor Comparison}

To examine the contrastive term during manipulation, we compare RT with RT+Self using predictors trained with and without that term. Each condition has ten trials on rugby, cube, rabbit, Kimwipe, normal tissue, and Kimtowel, using the rotation and extraction success criteria above. Rugby and Kimwipe occur in the policy demonstrations; the other four objects are unseen and are evaluated without any additional training.

The eight unseen conditions in Fig.~\ref{fig:objects} test different changes within the demonstrated motions. Rotation and extraction each use two unseen objects, head turning uses three unseen shapes, and small-bolt turning uses one unseen diameter. The M2.6 bolt lies between the two training diameters, whereas only the hexagonal head appears in training.
\begin{figure*}[!t]
\centering
\includegraphics[width=0.88\textwidth]{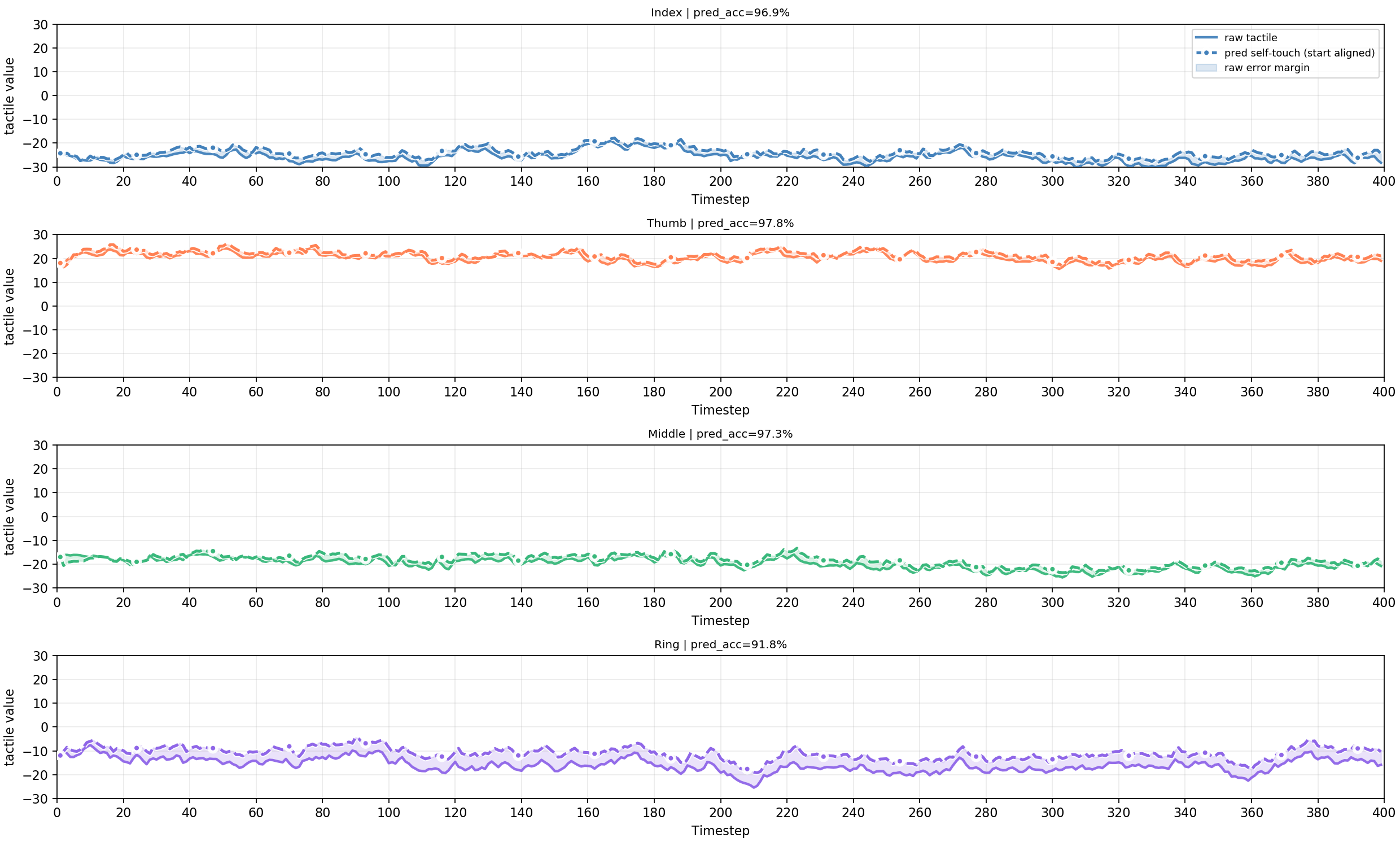}
\caption{Measured and predicted self-touch over a 400-step sequence, aligned at steps 1--399. Solid and dashed curves denote measured and predicted signals, respectively; shaded bands show the error margins.}
\label{fig:prediction}
\end{figure*}

\evalheading{Within-Task Motion and Contact}
At each control step, we take the norm of the change in the 16 joint angles and multiply it by the control rate (rad/s). Trial averages summarize movement speed. We examine speed because fingers must release and re-establish contact while the others hold the object: a rapid joint change at such a moment can break contact before another finger takes up the load. For the rugby toy and Kimwipe we use commanded speed because measured joint trajectories were unavailable.

We average the angles of the task fingers over joints and timesteps (rad). This measure describes the posture the hand uses to hold each object through the task.

We average the absolute joint torque over the task fingers and timesteps. We use measured torque for the bolts and the policy's predicted torque for the rugby toy and Kimwipe. We compare torque within each object and distinguish measured from predicted values.

Finger flexion is the mean angle of the three flexion joints of each task finger (rad).

\evalheading{Contact Features and Success}

An $L_2$-regularized logistic model ($C=1$) relates grasp
success to policy type and three standardized features:
load redistribution, fingertip concentration, and
inter-finger distance.

Redistribution is summarized by its 95th percentile
over loaded steps:
\begin{equation}
R(t)=\frac{1}{2}\sum_i
|s_i(t)-s_i(t-1)|,
\end{equation}
where $s_i(t)$ is finger $i$'s share of hand load.
Concentration is summarized by its 95th percentile
over task fingers:
\begin{equation}
\begin{aligned}
C_i(t) &= \sum_j
\left(\frac{p_{ij}(t)}{L_i(t)}\right)^2,\\
L_i(t) &= \sum_j p_{ij}(t),
\end{aligned}
\end{equation}
where $p_{ij}(t)$ is taxel-vector magnitude and
$L_i(t)>0$. The third feature is median task-finger
pair distance from forward kinematics.
These analyses describe associations with success.

For the bolt trials, we compare simultaneous finger activity with the overlap expected from the individual activity rates. We also measure the 95th percentile of commanded joint speed and the 90th percentile of fingertip distance while the fingers are closed. Upper percentiles are used instead of maxima to capture near-peak behavior while staying robust to single-step outliers; the slightly lower percentile is used for the gap because single-step kinematic distances are noisier.

\section{Evaluation}

\subsection{Phase I: Self-Touch Prediction}

\label{sec:phase1}

Figure~\ref{fig:prediction} compares measured and predicted tactile profiles for the four fingertips. For this sequence, the prediction accuracies are 96.9\% (index), 97.8\% (thumb), 97.3\% (middle), and 91.8\% (ring). Predictions follow the temporal variations, with a larger offset on the ring finger.

The ring fingertip falls outside the accuracy tolerance in 8.2\% of its taxel predictions in this sequence, compared with 2.2--3.1\% for the other fingertips. Its trace still follows the rise in measured touch near step 200, but the two traces remain separated over part of the later contact interval. The 6.0-point accuracy gap between ring and thumb therefore accompanies a difference in how closely the predicted touch follows the measured touch.

\begin{figure*}[!t]
\centering
\includegraphics[width=0.78\textwidth]{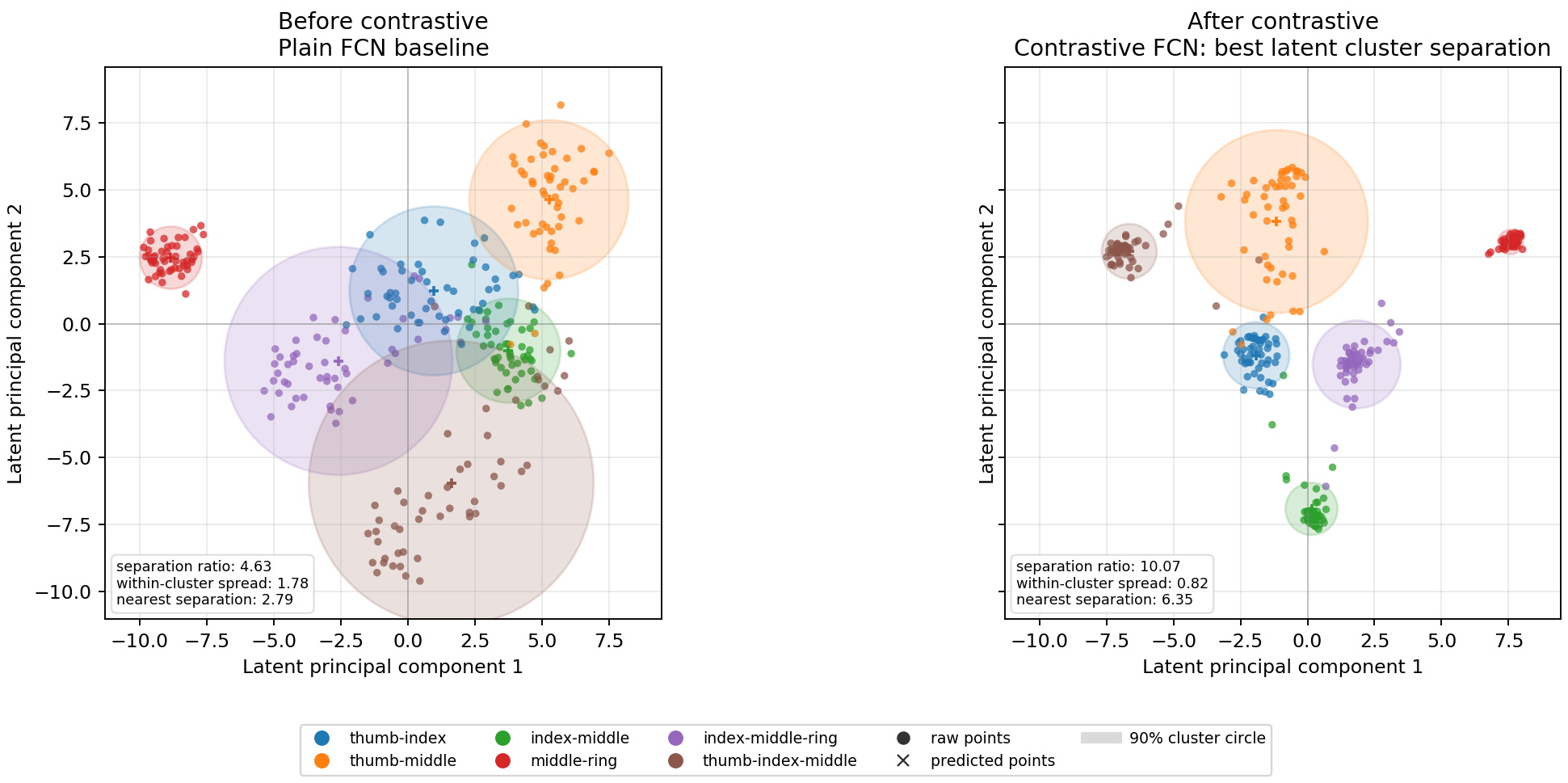}
\caption{PCA projection of self-touch clusters without (left) and with (right) contrastive learning. Colors identify contact configurations.}
\label{fig:latent}
\end{figure*}

\begin{figure}[!t]
\centering
\includegraphics[width=\columnwidth]{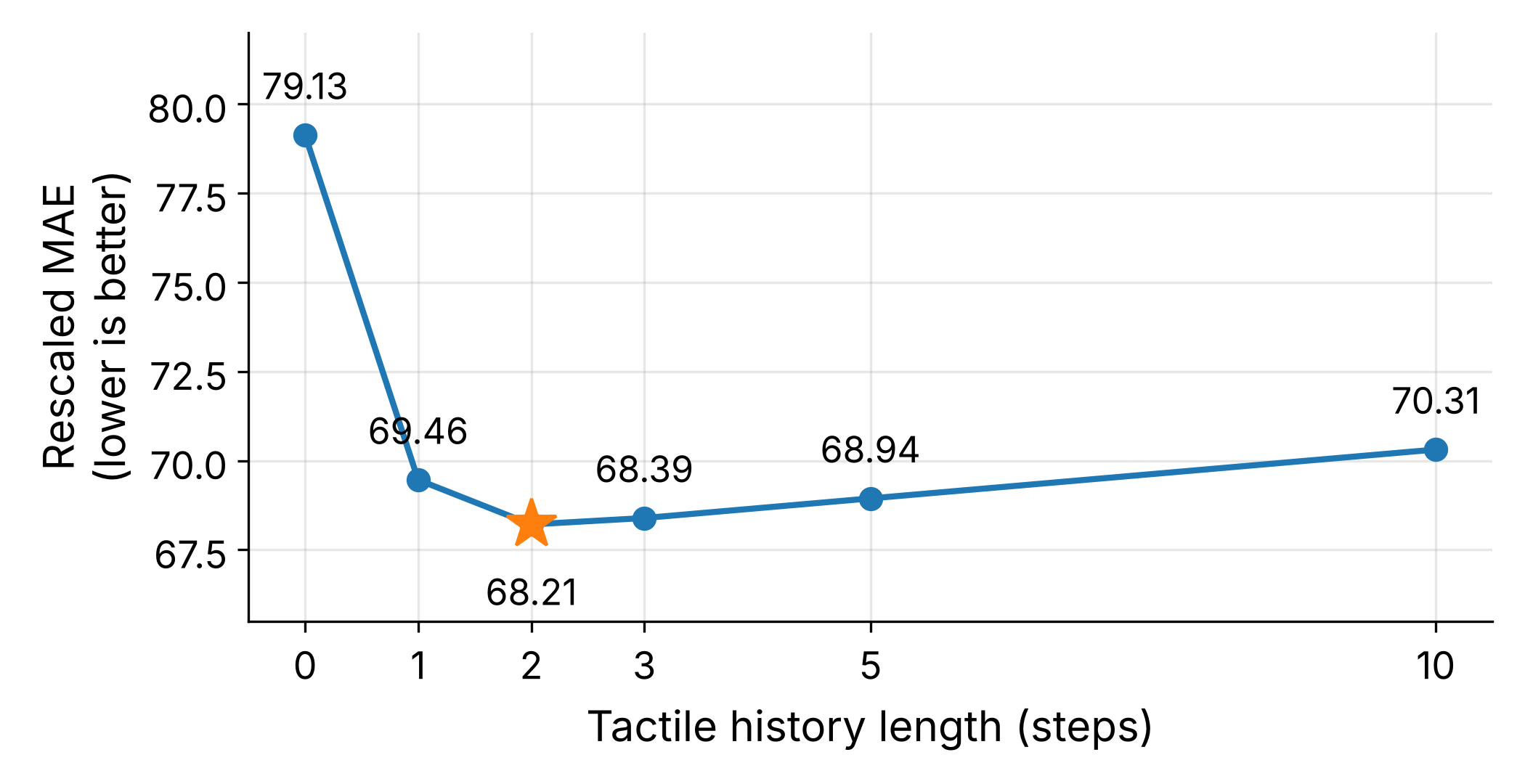}
\caption{Rescaled tactile prediction error versus the number of preceding tactile frames.}
\label{fig:timing}
\end{figure}

Figure~\ref{fig:latent} shows the contact embeddings before and after contrastive training. Within-cluster spread decreases to 0.82 from 1.78, while the cluster separation ratio increases to 10.07 from 4.63. The ratio compares the distance between contact groups with the spread within each group. Its increase means that samples from the same finger combination group more tightly relative to samples from other combinations. It measures contact separation, not the size of the tactile prediction error.

Two preceding tactile timesteps reduce raw MAE to approximately 47--57 units from 85--93 across backbones. In the separate history-length comparison (Fig.~\ref{fig:timing}), two timesteps yield the lowest rescaled MAE (68.21), followed by ten timesteps (70.31) and no history (79.13). A plausible explanation is that two frames are the shortest history that still captures the local trend of the tactile signal, i.e., whether contact is building or releasing, while longer histories add older samples that are less related to the current contact state and must be weighted down by the network. Without any history, the predictor must infer the contact state from posture and torque alone, which is ambiguous when different contacts produce similar postures. The deployed predictor therefore estimates touch at the current timestep using the two preceding tactile timesteps.

\begin{table}[!t]
\caption{Self-touch models with and without contrastive training (C). All columns report normalized score points. The cluster column scores contact separation; the raw cluster ratio is dimensionless.}
\label{tab:models}\centering\ts\footnotesize\renewcommand{\arraystretch}{1.12}
\begin{tabular}{lrrr}\toprule
Model & Composite & Prediction & Cluster\\\midrule
FCN &75.76&94.1&50.0\\
C-FCN &\textbf{81.76}&94.6&63.7\\
Temporal Mixer &76.27&95.8&49.0\\
C-Temporal &81.31&\textbf{96.3}&60.3\\
Mamba &75.55&92.8&51.3\\
C-Mamba &79.46&91.8&62.2\\
GRU-attention &71.39&90.0&45.4\\
C-GRU &78.15&87.6&\textbf{64.9}\\
Transformer &62.57&77.5&41.6\\
C-Transformer &66.29&76.3&52.3\\\bottomrule
\end{tabular}
\end{table}

Table~\ref{tab:models} shows how each model predicts touch and separates the six contact groups. We use a composite score because the policy needs both the expected tactile signal and information about which fingers are touching.

The contrastive temporal mixer has the highest prediction score (96.3\%), while the contrastive GRU has the highest normalized cluster score (64.9). The contrastive FCN ranks first on the combined score (81.76). 

\begin{figure*}[!t]
\centering
\includegraphics[width=\textwidth]{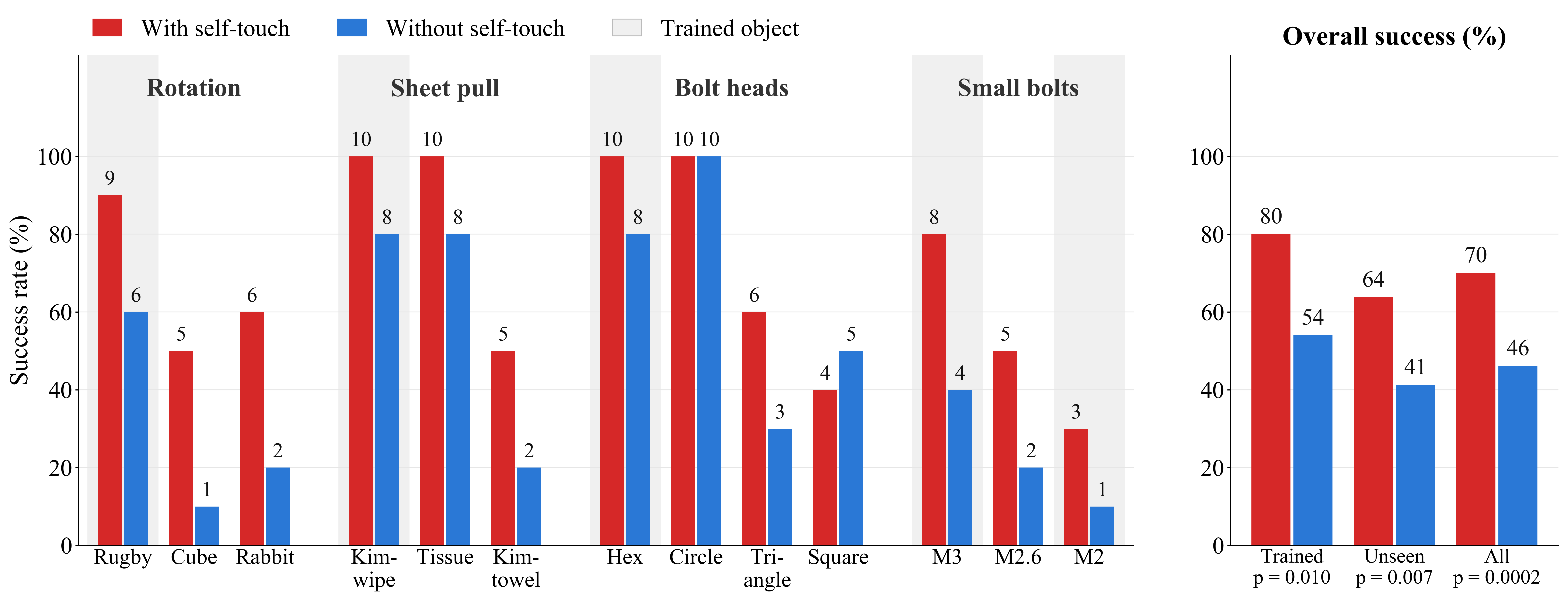}
\caption{Success in ten trials per object and policy (left) and pooled outcomes (right). Red denotes RT+Self and blue denotes RT. Shading marks demonstration objects.}
\label{fig:success}
\end{figure*}

\subsection{Phase II: Manipulation and Grasp}

\label{sec:phase2}

\subsubsection{Multi-Finger Manipulation Success}

Across 13 objects, RT+Self completed 91/130 trials (70.0\%), compared with 60/130 (46.2\%) for RT (Table~\ref{tab:success}, Fig.~\ref{fig:success}). Success reached 40/50 versus 27/50 on trained objects and 51/80 versus 33/80 on unseen objects (Fig.~\ref{fig:objects}). Eleven objects improved. Both policies completed every circular-head turn, and the square head favored RT by one trial.

\begin{table}[!t]
\caption{Multi-finger outcomes by object. Each object has ten trials per policy. Stars mark trained objects.}
\label{tab:success}\centering\ts\footnotesize\renewcommand{\arraystretch}{1.08}
\begin{tabular}{llrr}\toprule
Family & Object & RT+Self& RT \\\midrule
Rotation & Rugby* &9/10&6/10\\
 & Cube &5/10&1/10\\
 & Rabbit &6/10&2/10\\
Extraction & Kimwipe* &10/10&8/10\\
 & Normal tissue &10/10&8/10\\
 & Kimtowel &5/10&2/10\\
Head turning & Hexagonal* &10/10&8/10\\
 & Circular &10/10&10/10\\
 & Triangular &6/10&3/10\\
 & Square &4/10&5/10\\
Small bolt & M3* &8/10&4/10\\
 & M2.6 &5/10&2/10\\
 & M2* &3/10&1/10\\\midrule
\multicolumn{2}{l}{Trained objects} &40/50&27/50\\
\multicolumn{2}{l}{Unseen objects} &51/80&33/80\\
\multicolumn{2}{l}{All objects} &91/130&60/130\\\bottomrule
\end{tabular}
\end{table}

Rotation accounted for 11 of the 31 additional completions: RT+Self completed 20/30 turns versus 9/30 with RT. Eight of those 11 gains came from the unseen cube and rabbit, with four additional completions on each. Across all unseen objects, the gain was 22.5 percentage points (51/80 versus 33/80).

Small-bolt turning contributed nine additional completions (16/30 versus 7/30). Head turning contributed four (30/40 versus 26/40), despite the higher absolute success rate. The circular head was already at 10/10 with both policies, leaving no room for improvement on that object. Extraction contributed the remaining seven gains (25/30 versus 18/30), including three on the thick Kimtowel. Even with self-touch, Kimtowel reached only 5/10 extractions, compared with 10/10 on each thinner sheet.

\begin{table}[!t]
\caption{Published TaSA insertion results \cite{ponnivalavan2026tasa}.}
\label{tab:tasa}\centering\footnotesize
\renewcommand{\arraystretch}{1.12}
\begin{tabular*}{\columnwidth}{@{}l@{\extracolsep{\fill}}rrr@{}}\toprule
Task & RT+Self & RT & Gain (pp)\\\midrule
Paper clip & 57/60 (95.0\%) & 42/60 (70.0\%) & 25.0\\
Coin & 83/90 (92.2\%) & 61/90 (67.8\%) & 24.4\\
Pencil lead & 146/250 (58.4\%) & 66/250 (26.4\%) & 32.0\\\bottomrule
\end{tabular*}
\end{table}

The published two-finger TaSA trials provide a separate insertion reference (Table~\ref{tab:tasa}). RT+Self achieved 95.0\% versus 70.0\% on paper clips, 92.2\% versus 67.8\% on coins, and 58.4\% versus 26.4\% on pencil leads. At the unseen middle position, RT+Self completed 20/20 clip insertions versus 16/20 and 30/30 coin insertions versus 21/30.

\subsubsection{Contrastive Self-Touch During Manipulation}

\begin{figure}[!t]
\centering
\includegraphics[width=0.92\columnwidth]{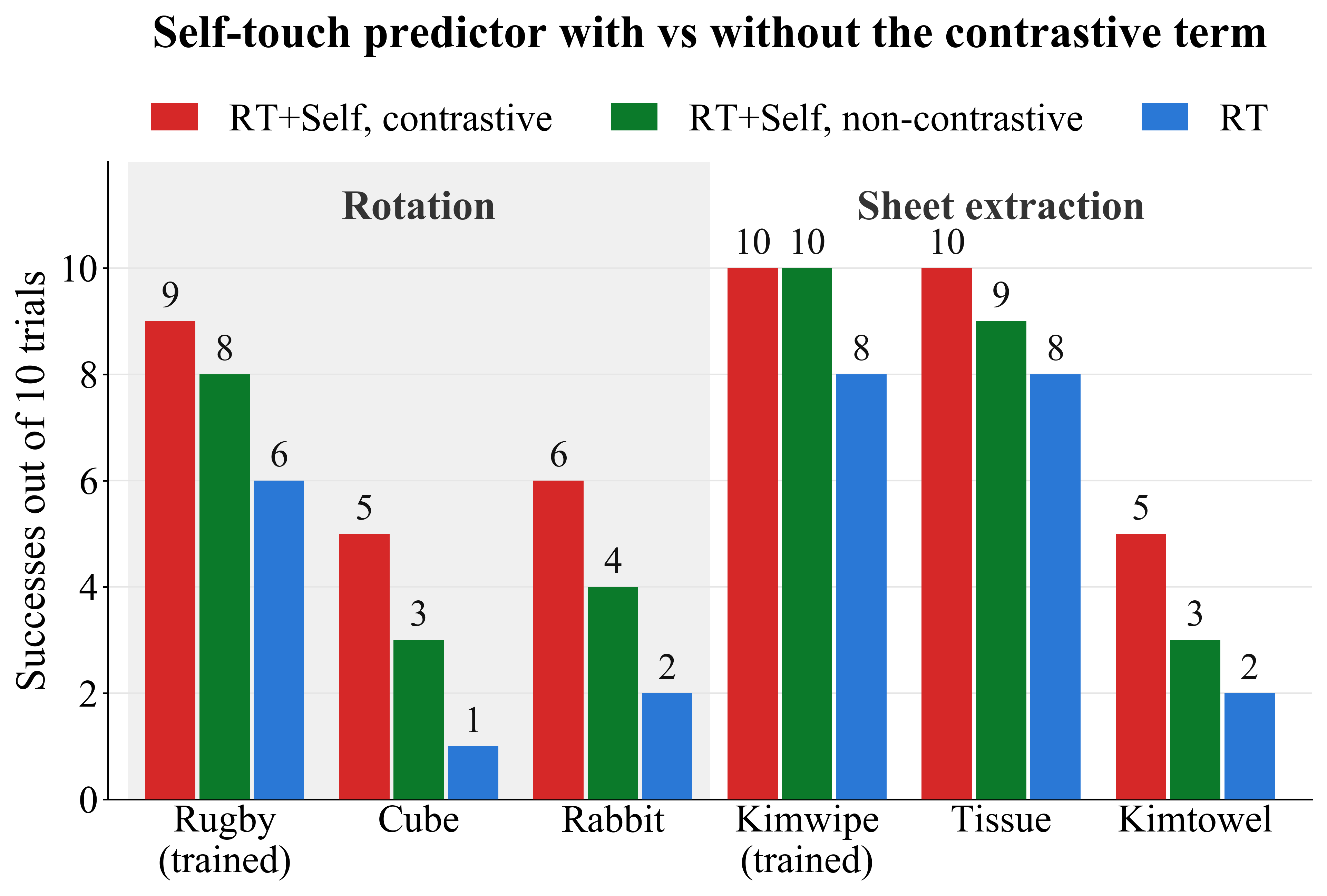}
\caption{Success with RT and RT+Self using non-contrastive or contrastive predictors. Each bar reports successes in ten trials; the demonstration objects are labeled as trained.}
\label{fig:contrastive_success}
\end{figure}

Contrastive RT+Self achieved 45/60 successes (75.0\%), followed by non-contrastive RT+Self at 37/60 (61.7\%) and RT at 27/60 (45.0\%) (Fig.~\ref{fig:contrastive_success}). With the self-touch input present in both policies, contrastive training raised rotation success to 20/30 from 15/30 and extraction success to 25/30 from 22/30. Seven of the eight additional successes occurred on unseen objects (26/40 versus 19/40). Kimwipe tied and the other five objects improved.

\subsubsection{Motion Across Objects Within Each Task}

\begin{figure}[!t]
\centering
\includegraphics[width=\columnwidth]{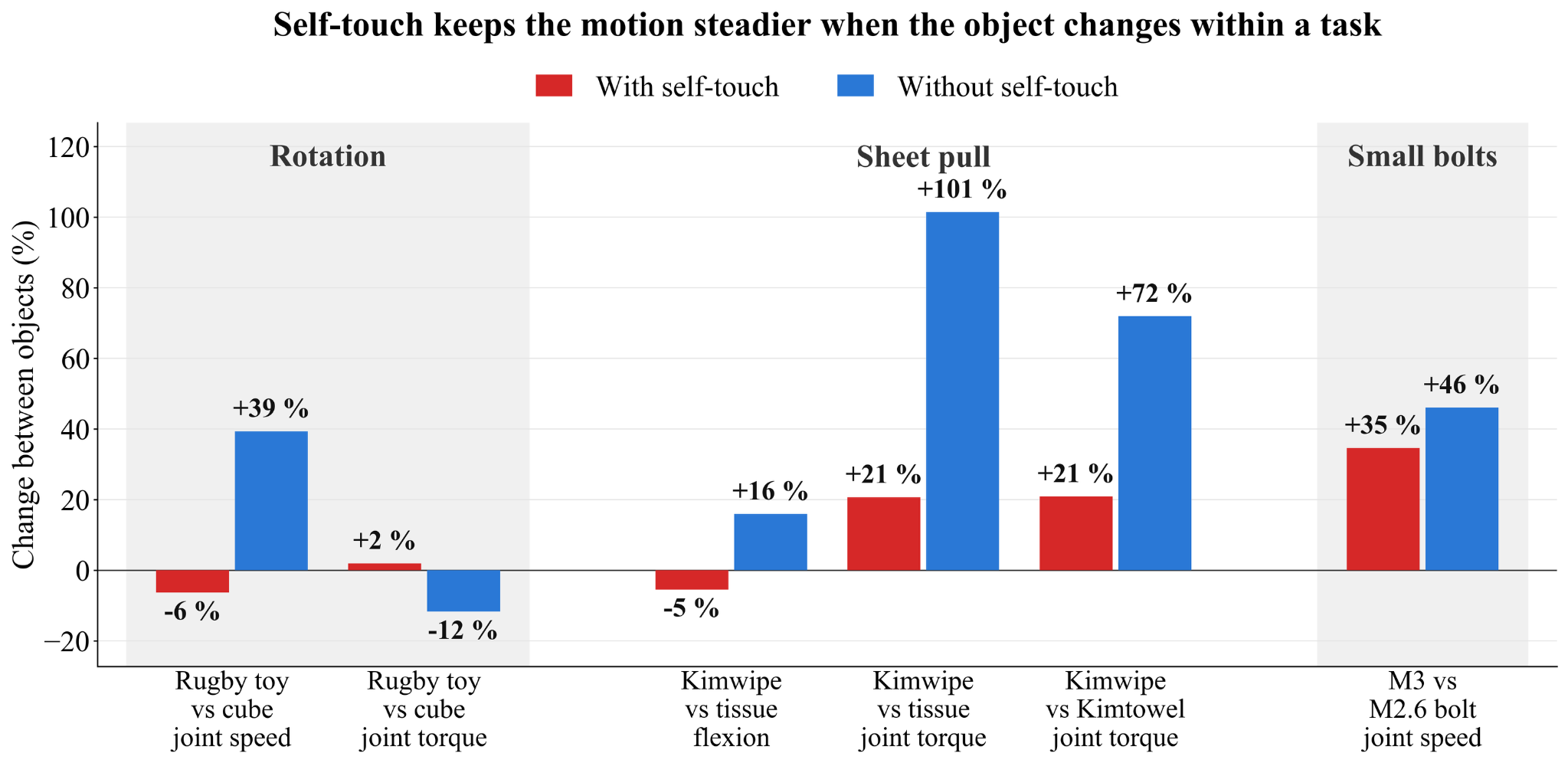}
\caption{Within-task changes between the labeled objects, computed separately for each policy. Rotation and sheet comparisons include commanded speed or predicted torque where measured trajectories were unavailable.}
\label{fig:motion}
\end{figure}

Figure~\ref{fig:motion} compares how the same policy changes its motion when the object changes within a task. Each bar is a same movement but object-to-object change for one policy. We use these comparisons alongside the policy differences on individual objects to interpret success.

\begin{figure*}[!t]
\centering
\includegraphics[width=0.75\textwidth]{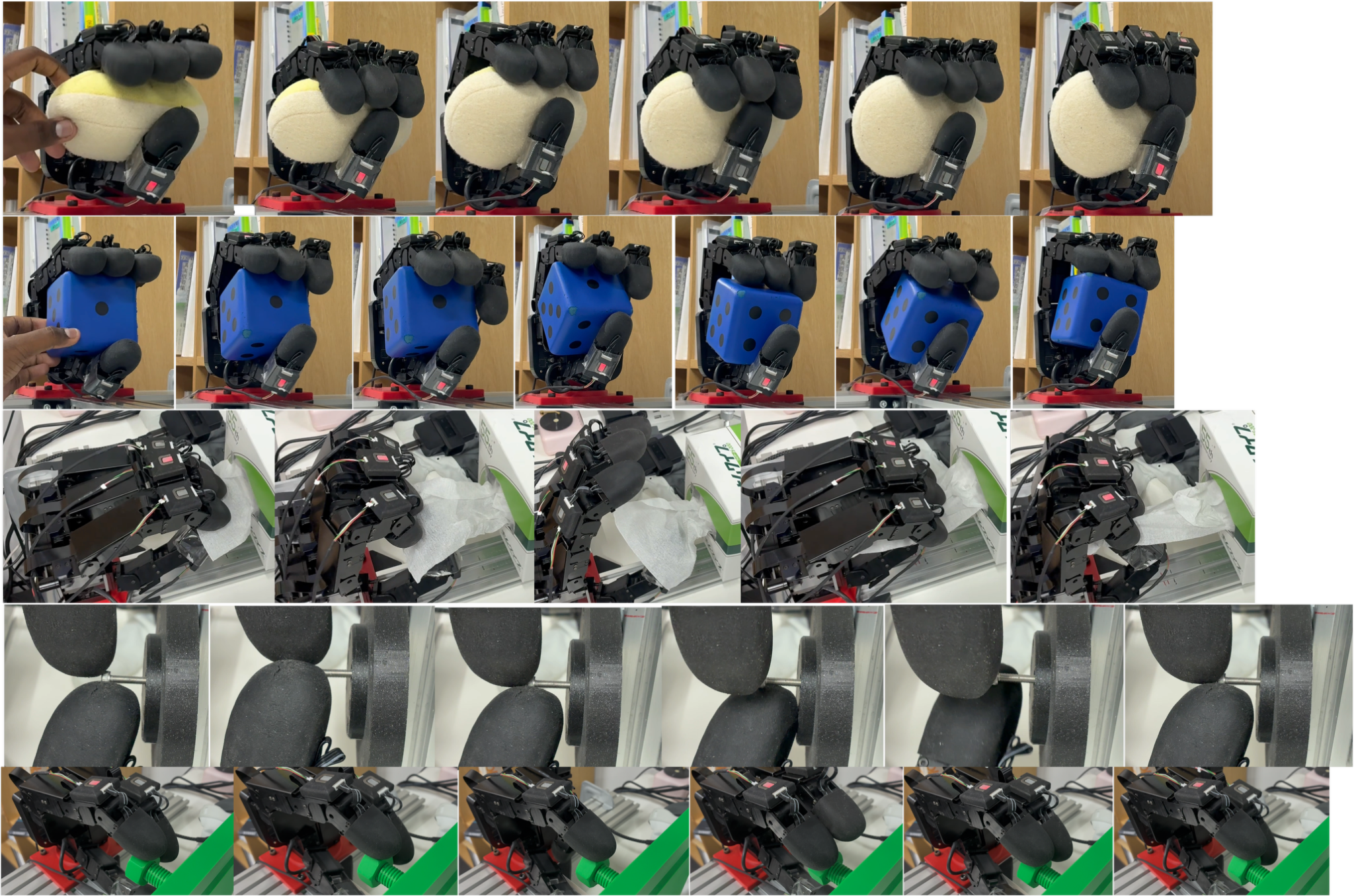}
\caption{Four trained sequences and one unseen sequence, read from left to right. From top to bottom: rugby toy rotation, cube rotation (unseen), Kimwipe extraction, small-bolt turning, and large-head turning.}
\label{fig:taskphotos}
\end{figure*}

Figure~\ref{fig:taskphotos} illustrates the finger movements during rotation, extraction, and turning.

During rotation, the rugby--cube speed difference was $-6\%$ with RT+Self versus $+39\%$ with RT, and the torque difference was $+2\%$ versus $-12\%$. On rugby, RT+Self used an 11\% larger mean joint angle and 12\% greater finger flexion than RT, with 13\% lower predicted torque. This more closed posture accompanied 9/10 successful turns versus 6/10. On the unseen cube, success reached 5/10 versus 1/10 while the speed and torque differences between objects remained smaller.

During extraction, the Kimwipe--tissue flexion difference was $-5\%$ with RT+Self versus $+16\%$ with RT. The torque difference was $+21\%$ versus $+101\%$ for Kimwipe and tissue, and $+21\%$ versus $+72\%$ for Kimwipe and Kimtowel. On Kimwipe, RT+Self used a 22\% larger mean joint angle, 23\% greater flexion and 15\% lower commanded speed at the same predicted torque as RT. The hand maintained the pinch through 10/10 extractions versus 8/10. On thick Kimtowel, success reached 5/10 versus 2/10 despite the greater difficulty of pulling this material.

\begin{figure}[!t]
\centering
\includegraphics[width=0.95\columnwidth]{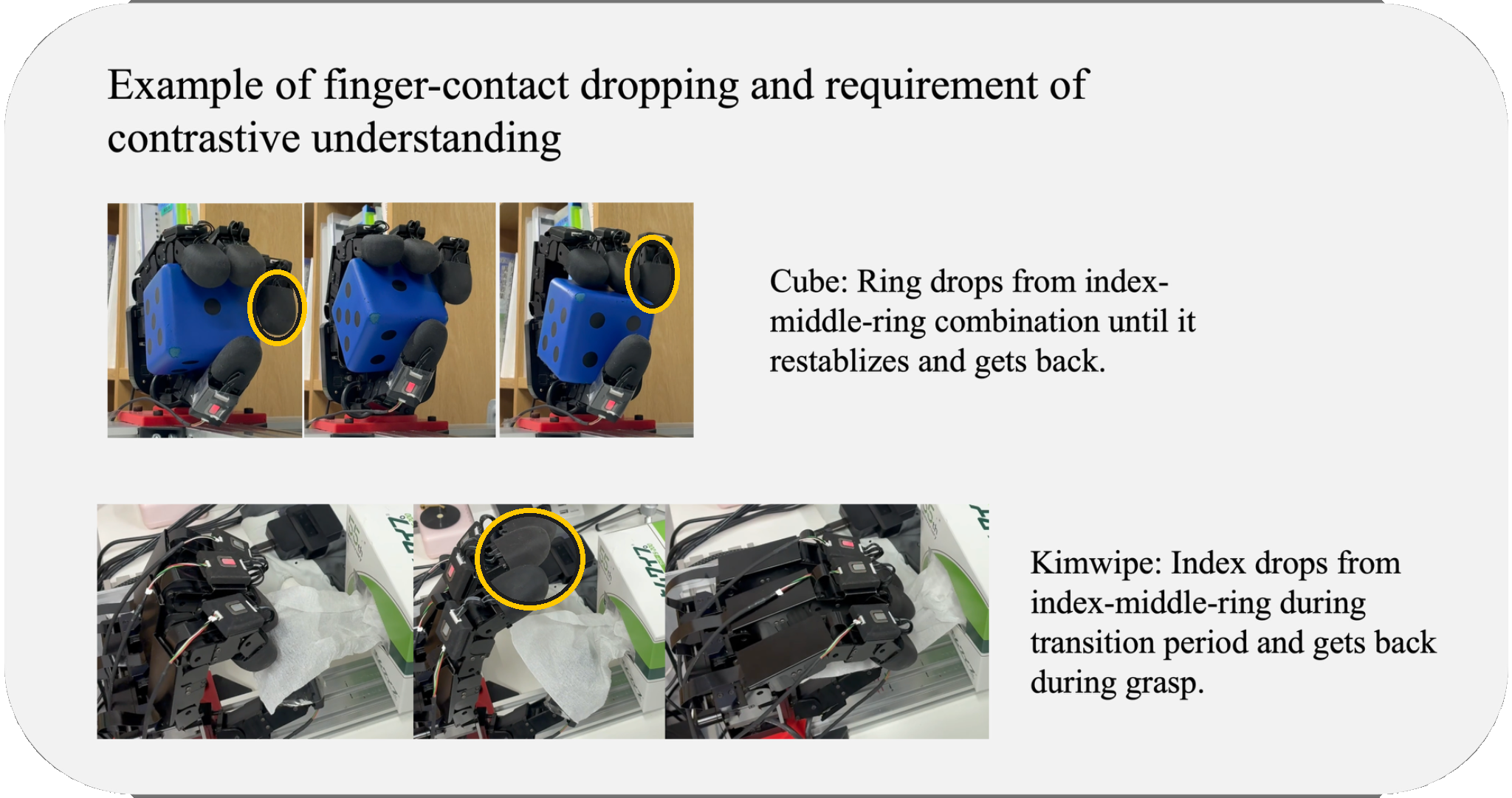}
\caption{Temporary loss and recovery of finger contact during cube rotation (top) and Kimwipe extraction (bottom). Yellow ellipses mark the finger to focus on: the released fingertip and its re-established contact.}
\label{fig:contactphotos}
\end{figure}

Contact loss and recovery clarify what the average joint angles conceal (Fig.~\ref{fig:contactphotos}). During cube rotation the ring finger releases and rejoins the index--middle--ring group. During Kimwipe extraction the index finger releases and regains contact while the sheet stays in the hand. Both sequences illustrate how a finger can reposition while the remaining fingers retain the object. They provide qualitative examples of recovery.

During small-bolt turning, the M3--M2.6 speed difference was $+35\%$ with RT+Self versus $+46\%$ with RT. On M3, measured speed was 24\% lower, mean joint angle 2\% lower, flexion 5\% lower and measured torque 16\% higher than with RT. This posture left the fingers less flexed during turning, with success reaching 8/10 versus 4/10 on M3 and 5/10 versus 2/10 on M2.6. These measurements describe slower change in motion associated with improved completion. Across the three small bolts, RT+Self completed 8/10 M3 turns, 5/10 M2.6 turns, and 3/10 M2 turns. 

\begin{figure}[!t]
\centering
\includegraphics[width=0.84\columnwidth]{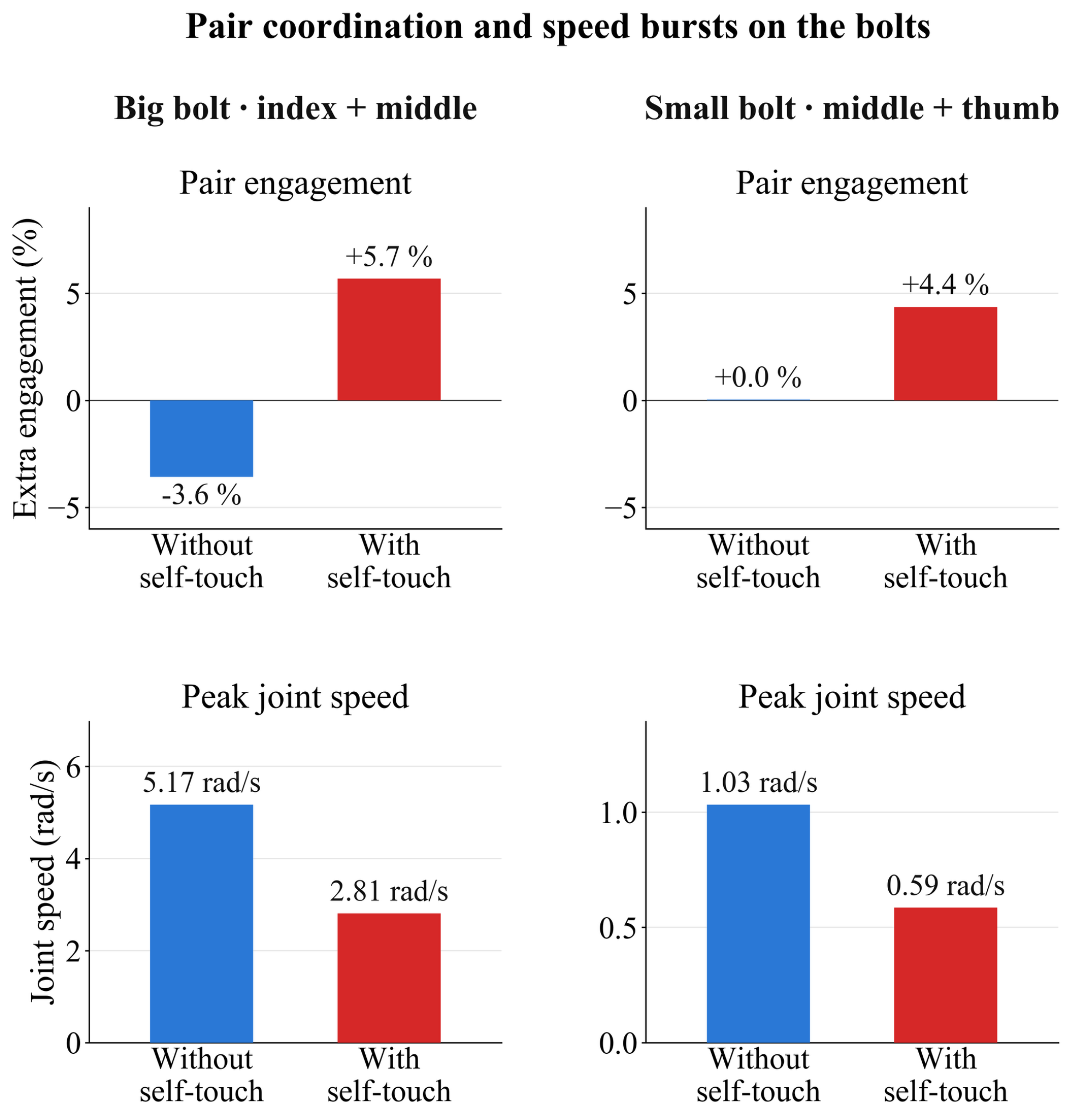}
\caption{Finger-pair activity and 95th-percentile commanded joint speed in selected large- and small-bolt trials.}
\label{fig:coord}
\end{figure}

\subsubsection{Speed and Finger Coordination During Bolt Turning}
\begin{figure}[!t]
\centering
\includegraphics[width=0.95\columnwidth]{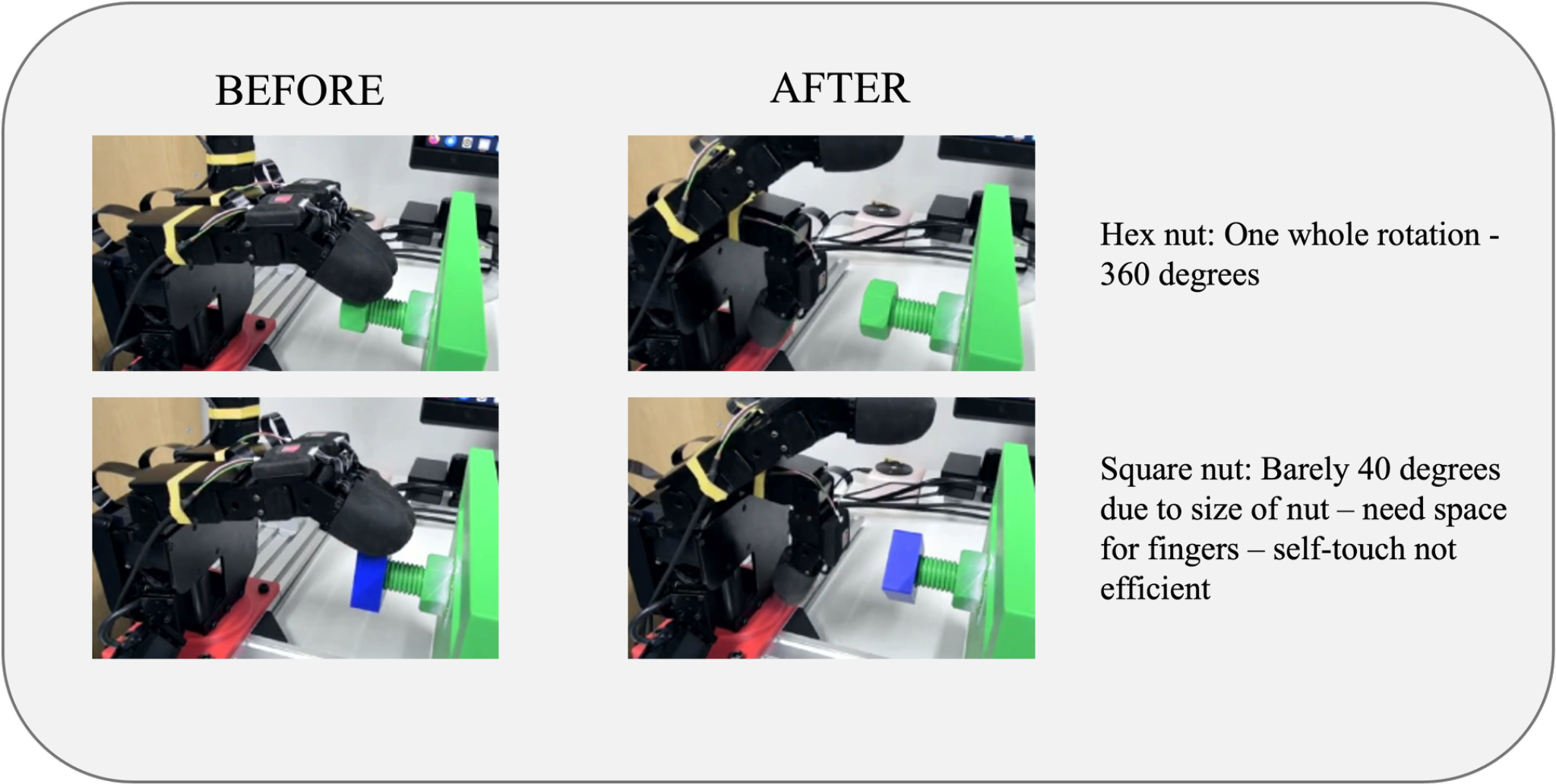}
\caption{Start and end of two turning trials. The hexagonal nut completes one turn (top). The square nut stops after a partial turn (bottom).}
\label{fig:nutphotos}
\end{figure}

Lower peak speeds accompanied more successful turning in the trained bolt settings (Fig.~\ref{fig:coord}). On the large bolt, the 95th-percentile commanded joint speed fell to 2.81 from 5.17~rad/s, while excess index--middle engagement reached $+5.7\%$ versus $-3.6\%$. On the small bolt, this peak speed fell to 0.59 from 1.03~rad/s while excess middle--thumb engagement reached $+4.4\%$ versus 0\%. The upper-end speeds were 46\% lower on the large bolt and 43\% lower on the small bolt. Slower bursts coincided with greater overlap between the supporting fingers, consistent with maintaining contact as a finger releases and takes a new grip. Conversely, the failures indicate where speed hurts: fast bursts concentrate at the regrasp moment, when one finger has released and fewer fingers hold the object, and a fast motion there can displace the head or slip past the next face, stalling the turn between faces as in the square-head trial of Fig.~\ref{fig:nutphotos}. The advantage concerns peak speed only: mean measured speed on the hex head was 4\% higher with RT+Self.

\begin{figure}[!t]
\centering
\includegraphics[width=0.88\columnwidth]{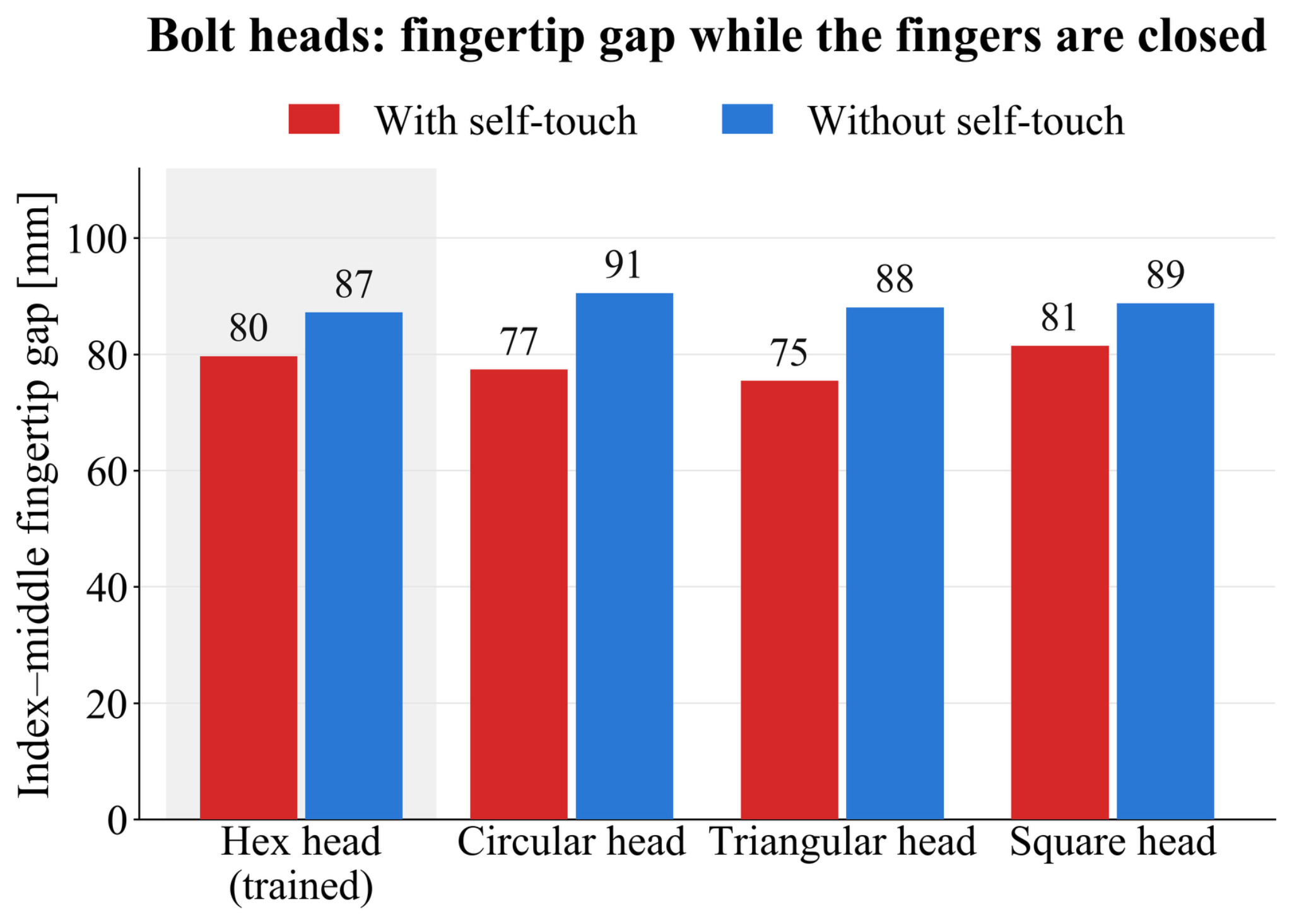}
\caption{90th-percentile index--middle fingertip gap during closed-finger motion on trained and unseen heads.}
\label{fig:gap}
\end{figure}

Figure~\ref{fig:gap} shows closer fingertip spacing with RT+Self across all four heads. On the triangular head the closed-finger gap fell to 75 from 88~mm as success rose to 6/10 from 3/10. On the circular head the gap fell to 77 from 91~mm and both policies completed 10/10 turns. On the square head, RT completed 5/10 turns versus 4/10 with RT+Self, despite a smaller RT+Self gap (81 versus 89~mm).

The recovery of a turning grip also depends on whether the next face is reachable. In the illustrated square trial the fingers turned the nut only about $40^{\circ}$, compared with a full turn on the hexagon (Fig.~\ref{fig:nutphotos}). The square corner may have limited clearance for regrasping. The hexagonal and square heads had similar closed-finger gaps with RT+Self (80 and 81~mm), yet completion differed by six trials (10/10 versus 4/10). The gap captures how closely the fingers close, while the turning sequence shows whether they can acquire the next face.

\begin{figure}[!t]
\centering
\includegraphics[width=0.92\columnwidth]{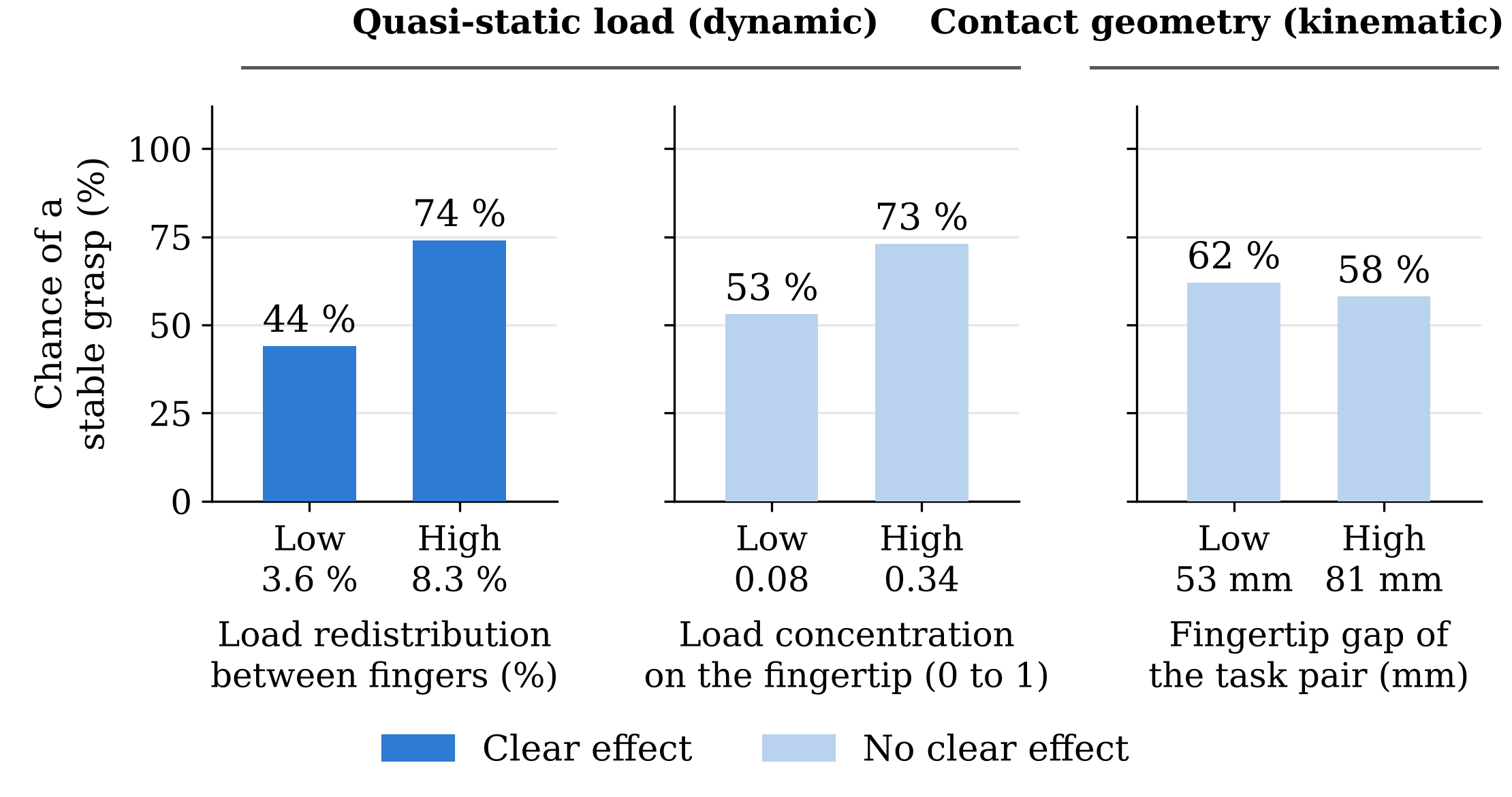}
\caption{Fitted grasp success at the 10th and 90th percentiles of each feature.}
\label{fig:grasp}
\end{figure}

\subsubsection{Contact Features and Grasp Success}

Across 53 recorded trials, load redistribution was the strongest predictor of grasp success (Fig.~\ref{fig:grasp}). Fitted success rose from 44\% at low redistribution (3.6\% of hand load per step) to 74\% at high redistribution (8.3\%), a gain of 30\%. This fits the idea that stable grasps depend on fingers sharing load, with one finger taking up load as another releases.

Fingertip concentration showed a smaller trend in the same direction (73\% at high vs.\ 53\% at low concentration), though this effect was less clear. Success changed little with finger spacing (62\% at 53~mm vs.\ 58\% at 81~mm), so performance held across the tested gaps.

\section{Conclusion}
We presented M-TaSA, a two-phased deep predictive framework that extends tactile sensory attenuation to multi-finger grasping and manipulation. In Phase I, contrastive learning organized different self-touch configurations, while position, torque, and short tactile history improved self-touch prediction. In Phase II, the learned self-touch model was kept frozen and used alongside raw tactile feedback for recurrent motion generation. Across five trained settings and eight unseen objects, M-TaSA improved manipulation success from 46.2\% to 70.0\%, demonstrating better robustness and generalization across different object geometries. Further analysis showed that these improvements depended on task-specific contact behavior rather than simply increasing contact force. However, failures with the square-head object suggest that the contribution of self-touch varies with object geometry and learned policy behavior. Future work will extend self-touch learning toward a body-aware model of the entire hand, incorporating complex finger-to-palm and hand-to-hand contacts to better interpret dense force and tactile interactions during dexterous manipulation.

\bibliographystyle{IEEEtran}
\bibliography{references}
\end{document}